\documentclass[10pt,twocolumn,letterpaper]{article}

\usepackage[T1]{fontenc}
\usepackage[pagenumbers]{cvpr}
\usepackage{array}
\usepackage{tabularx}

\ifdefined\XeTeXversion
  \catcode"2014=\active
  \catcode"2013=\active
  \catcode"2019=\active
  \def—{\textemdash{}}
  \def–{\textendash{}}
  \def’{\textquoteright{}}
\fi

\usepackage{titletoc}
\usepackage{enumitem}

\definecolor{cvprblue}{rgb}{0.21,0.49,0.74}
\usepackage[pagebackref,breaklinks,colorlinks,allcolors=cvprblue]{hyperref}

\def\confName{CVPR}
\def\confYear{2027}

\title{CounterPhys: Benchmarking Physical Intuition in Multi-Mechanism Counterfactual Video Reasoning}

\author{%
Lijing Luo\textsuperscript{1,*}\quad
Ruizhe Zhou\textsuperscript{1,*}\quad
Kun Xiang\textsuperscript{1}\quad
Quanlin Chen\textsuperscript{1}\quad
Zijun Wang\textsuperscript{1}\\
Xi Chen\textsuperscript{2}\quad
Mengze Yuan\textsuperscript{3}\quad
Yuhan Li\textsuperscript{1}\quad
Weijie Huang\textsuperscript{4}\quad
Haijun Wu\textsuperscript{4}\\
Shunlin Rong\textsuperscript{4}\quad
Jingbin Tan\textsuperscript{1,\dag}\quad
Xiaodan Liang\textsuperscript{1,\dag}\\[0.45em]
{\normalsize\textsuperscript{1}School of Intelligent Systems Engineering, Sun Yat-sen University}\\
{\normalsize\textsuperscript{2}Department of Psychology, Sun Yat-sen University, Guangzhou, China}\\[0.15em]
{\normalsize\textsuperscript{3}Department of Philosophy, Sun Yat-sen University, Guangzhou, China}\\[0.15em]
{\normalsize\textsuperscript{4}Tencent, Shenzhen, China}\\[0.15em]
{\normalsize\textsuperscript{*}Equal contribution\qquad\textsuperscript{\dag}Corresponding authors}%
}

\usepackage{capt-of}

\makeatletter
\let\original@maketitle\@maketitle

\def\@maketitle{%
    \original@maketitle
    \begin{minipage}{\textwidth}
        \centering
        \vspace{8pt}
        \includegraphics[width=1.0\linewidth]{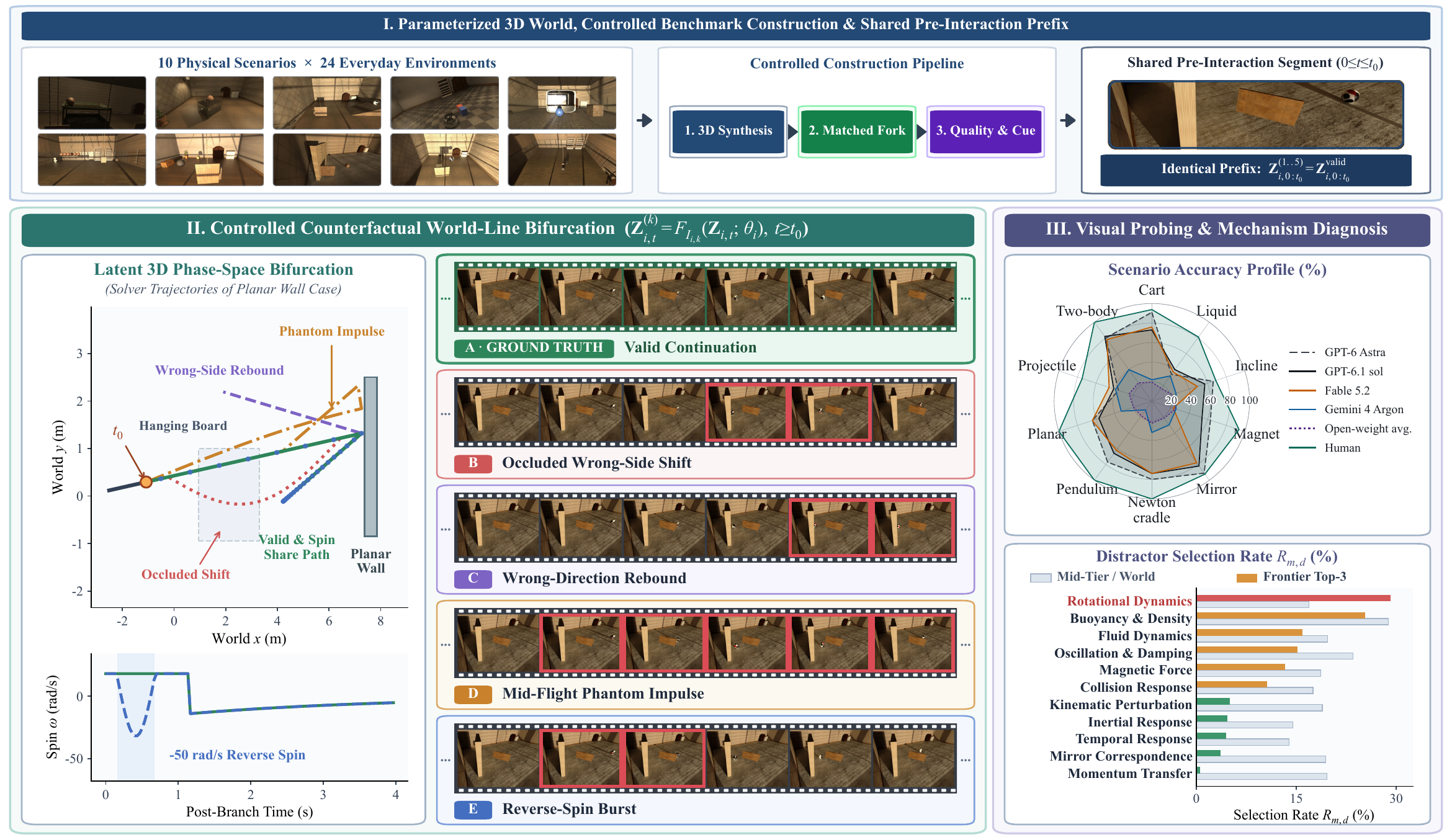}
        \captionof{figure}{
    \textbf{Overview of CounterPhys.} 
  \textbf{(I)} Across $10$ physical scenarios and $24$ indoor environments, our controlled synthesis pipeline generates $1{,}000$ instances ($5{,}000$ clips) where all five candidates share an identical pre-interaction prefix ($0 \le t \le t_0$). 
  \textbf{(II)} Beyond $t_0$, targeted simulator interventions branch the 3D trajectory and spin state into one valid continuation (\textbf{A}, green) and four counterfactual distractors (\textbf{B}--\textbf{E}, with violation windows framed in \emph{red}). 
  \textbf{(III)} Benchmarking $22$ models against humans ($90.6\%$) reveals large scenario-level gaps (\emph{top}) and acute frontier failures in rotational, buoyancy, and fluid mechanisms via distractor selection rate $R_{m,d}$ (\emph{bottom}).}
    \label{fig:overview}
    \end{minipage}
    \vspace{12pt}
}
\makeatother
\begin{document}

\maketitle
\begin{abstract}
Evaluating intuitive physics in multimodal foundation models is essential for assessing their readiness for embodied intelligence and world modeling. However, existing benchmarks often rely on simplified scenes, narrow physical rules, and coarse video-level judgments. We introduce \textbf{CounterPhys}, a counterfactual video benchmark comprising $1{,}000$ instances ($5{,}000$ videos) across ten physical scenario categories in diverse everyday environments. CounterPhys evaluates two complementary dimensions of physical understanding: \textit{Intuitive Physical Causality}, assessing whether models identify physically justified interaction outcomes, and \textit{Physical Process Consistency}, examining whether they detect violations in spatiotemporal, rotational, and correspondence dynamics. Each instance pairs a shared pre-interaction clip with one physically valid continuation and four matched-state counterfactual distractors annotated with fine-grained physical mechanisms. Evaluating 22 vision-language, embodied, and world models alongside human participants reveals a substantial gap: even the strongest reasoning model reaches only $68.2\%$ accuracy compared with $90.6\%$ for humans, while most open-weight and world models hover near chance. Fine-grained diagnosis shows that while frontier models handle basic rigid-body translation, they frequently fail on fluid drag, 3D ballistics, occlusion depth ordering, damping equilibrium, and rotational consistency, favoring visually salient narratives over physical constraint verification.
\end{abstract}
\section{Introduction}
\label{sec:intro}

Deploying embodied agents and multimodal foundation models in the physical world demands robust physical reasoning, the ability to comprehend, predict, and evaluate object dynamics~\citep{2025_IntPhys2_Bordes,2026_PhysInOne_Zhou}. Under the violation-of-expectation (VoE) paradigm, this capability is probed by assessing whether observed motion is physically plausible~\citep{2024_GRASP_Jassim,2025_IntPhys2_Bordes}: internalized physical knowledge generates predictive expectations, and deviations from these expectations signal violations.

Recent studies consistently reveal substantial deficiencies in visual physical reasoning~\citep{2025_PhysBench_Chow,2024_GRASP_Jassim,2025_IntPhys2_Bordes,2025_PixelsToPrinciples_Ballout,2025_VJEPAPhys_Garrido,2025_MVP_Krojer,2025_PhysFailDiag_Bagdonaviciute,2025_HiddenVLM_Fu,2026_PhysMind_Yang,2026_VisPhyWorld_Liang,2024_LLMPhy_Cherian,2025_SIMPACT_Liu,2026_World2VLM_Zhang,2026_LayerwiseIPE_Punzo,2026_NICEFACT_Lan,2025_VJEPA2_Assran}. Although vision-language models (VLMs) excel at semantic commonsense, they struggle with physical dynamics~\citep{2025_PhysBench_Chow}: on binary plausibility benchmarks such as GRASP Level~2 and IntPhys~2, models perform near chance whereas humans reach roughly $80\%$ and near-ceiling accuracy, respectively~\citep{2024_GRASP_Jassim,2025_IntPhys2_Bordes}.

Despite exposing these gaps, existing benchmarks remain diagnostically coarse. First, they primarily test binary principles (e.g., object permanence and impenetrability) using simplified geometries, overlooking everyday interactions governed by continuous properties such as mass, friction, magnetic fields, and fluid viscosity~\citep{2024_GRASP_Jassim,2025_IntPhys2_Bordes}. Second, holistic clip-level labels obscure where and why physical consistency breaks down~\citep{2025_IntPhys2_Bordes}: as recent video-generation studies note, clips with plausible initial states and outcomes can still harbor mid-trajectory kinematic, rotational, or dissipative flaws that coarse binary judgments miss~\citep{2024_PhyGenBench_Meng,2026_PhysTrace_Yoo,2026_PhysionEval_Zhang,2025_TRAVL_Motamed}.

To bridge this diagnostic gap, we introduce \textbf{CounterPhys}, a controlled counterfactual benchmark spanning ten common physical scenarios (Fig.~\ref{fig:overview}). Each instance presents five complete candidate videos branching from an identical initial state: one physically valid continuation and four controlled counterfactuals sampled from a broader set of physically implausible alternatives. CounterPhys evaluates two complementary dimensions: (i) \textit{Intuitive Physical Causality}, assessing whether interaction outcomes follow from object properties and initial conditions, and (ii) \textit{Physical Process Consistency}, assessing whether spatiotemporal, rotational, and correspondence dynamics evolve coherently throughout the process. Diverse indoor environments, camera trajectories, and material parameters further minimize reliance on superficial visual shortcuts.

Our contributions are summarized as follows:
\begin{enumerate}
    \item \textbf{A controlled counterfactual benchmark.}
    We introduce CounterPhys, comprising $1{,}000$ instances ($5{,}000$ candidate videos) across ten physical scenarios and thirteen fine-grained physical mechanisms, enabling joint evaluation of \textit{Intuitive Physical Causality} and \textit{Physical Process Consistency} from identical pre-interaction states.

    \item \textbf{A comprehensive multimodal evaluation.}
    We evaluate $22$ proprietary and open-weight vision-language, embodied, and world models alongside human participants ($90.6\%$), showing that even the strongest reasoning model reaches only $68.2\%$, while most open-weight and world models remain close to the $20\%$ chance baseline, with pronounced weaknesses in fluid dynamics, 3D projectile motion, and rotational dynamics.

    \item \textbf{Fine-grained diagnosis of physical reasoning failures.}
    Combining mechanism-level selection rates with reasoning-trace analysis and comparison against human rationales, we identify three recurring model failure patterns: post-hoc scene rationalization, 2D projection bias under 3D occlusion, and action-salience bias with insufficient rotational reasoning. These patterns reveal a contrast between models' tendency to rationalize physical inconsistencies and humans' frequent reliance on scene-level physical constraints.
\end{enumerate}

\begin{figure*}[t]
    \centering
    \includegraphics[width=0.85\textwidth]{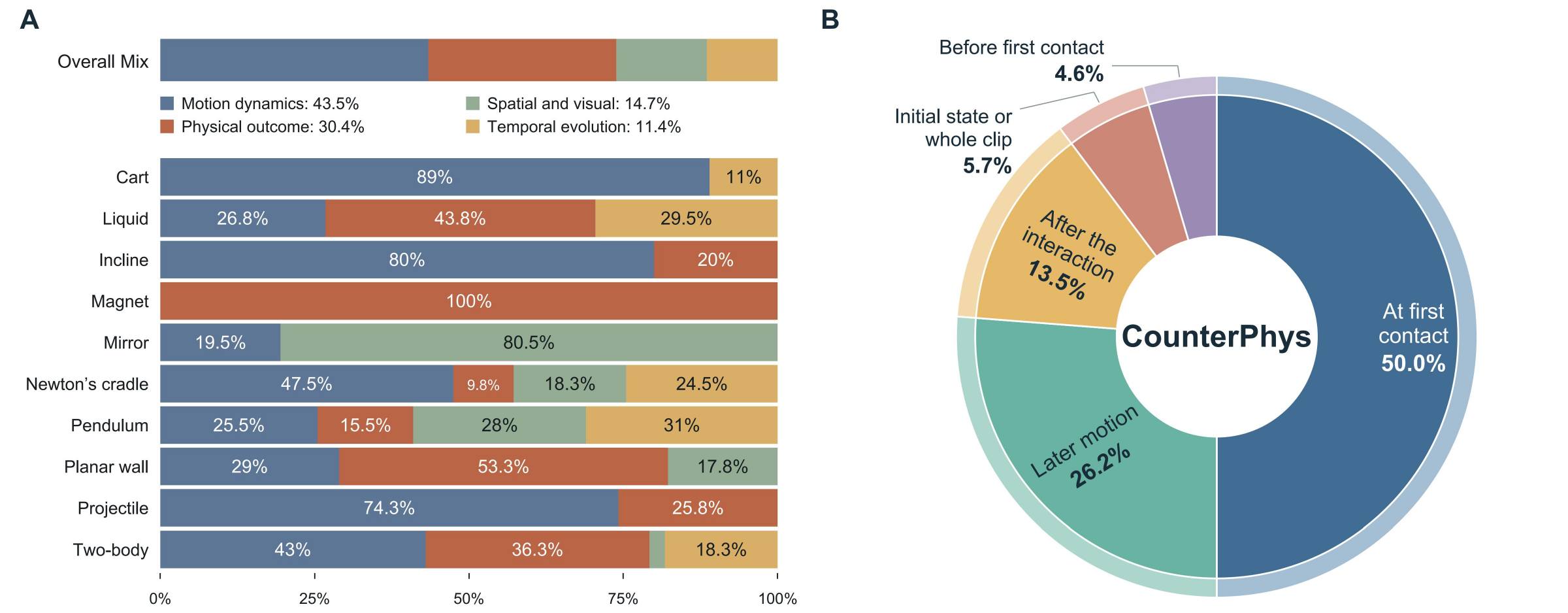}
    \caption{
    Overview of the counterfactual composition and physical scenarios in CounterPhys.
    (A) Distribution of the four counterfactual intervention categories across the
    entire benchmark and individual physical scenarios, illustrating the diversity
    of intervention types within each scenario.
    (B) Temporal distribution of interventions across five stages of physical
    processes, from the initial state and before the first contact to the first
    contact, subsequent interactions, and later motion.
    }
    \label{fig:scenarios}
\end{figure*}
\section{Related Work}
\label{sec:related}

\subsection{Evaluations of physical reasoning}
\label{sec:related-judge}

Benchmarks of physical reasoning cover properties, relations, quantities, and whether a depicted motion is implausible \citep{2023_BenchPhysAI_Melnik,2023_NEWTON_Wang,2020_PIQA_Bisk,2026_PAIBench_Zhou,2025_TRAVL_Motamed,2019_PHYRE_Bakhtin,2021_Physion_Bear,2022_CRIPPVQA_Patel,2024_IPHYRE_Li}.
PhysBench poses 10{,}002 interleaved video, image, and text items to 75 VLMs across object properties, relations, scenes, and dynamics \citep{2025_PhysBench_Chow}.
QuantiPhy asks for numerical estimates of size, velocity, and acceleration rather than a plausibility judgment \citep{2026_QuantiPhy_Li}.
PhysicsMind tests center-of-mass, lever equilibrium, and inertial motion on paired real and simulated videos \citep{2026_PhysicsMind_Mak}.
Possibility tests use paired plausible and implausible videos \citep{2022_IntPhys_Riochet}.
GRASP Level~2 scores principles such as solidity and object permanence \citep{2024_GRASP_Jassim}.
IntPhys~2 contains 1,416 clips of about 10 seconds, with swapped possible and impossible pairs for permanence, immutability, and continuity \citep{2025_IntPhys2_Bordes}.
CLEVRER evaluates object-centric event understanding through description, explanation, prediction, and counterfactual questions \citep{2020_CLEVRER_Yang}.
CoPhy studies counterfactual prediction after changes to a mechanical scene's initial conditions \citep{2020_CoPhy_Baradel}.
InPhyRe alters the state after a collision so that the subsequent motion violates real physical laws \citep{2026_InPhyRe_Sreekumar}.
Physion++ requires latent properties, including mass, friction, elasticity, and deformability, to be read from how objects move before the outcome is predicted.
Models trained under standard regimes do not acquire that inference on their own \citep{2023_PhysionPP_Tung}.
ContPhy extends property reasoning to continuous physical concepts in video \citep{2024_ContPhy_Zheng}.
MVP builds minimal video pairs so that a visual shortcut and the physical evidence can be told apart \citep{2025_MVP_Krojer}.
CausalPhys tests physical reasoning through a causal scaffold \citep{2026_CausalPhys_Tang}.
PhysVista evaluates perception, reasoning, and assessment over real and generated videos, including counterfactual questions and principle violations \citep{2026_PhysVista_Peng}.

\subsection{Physics-grounded video}
\label{sec:related-train}

Large synthetic collections already provide videos of physically lawful events.
PhysInOne provides 153,810 dynamic 3D scenes and 2 million videos over 71 phenomena, and is used for generation, future-frame prediction, property estimation, and motion transfer \citep{2026_PhysInOne_Zhou}.
The released clip is the outcome the simulator produces.
On VideoPhy, the best generator tested satisfies both the caption and the physical laws on 39.6\% of instances \citep{2025_VideoPhy_Bansal}.
LikePhys compares likelihood estimates for paired physically valid and invalid clips \citep{2026_LikePhys_Yuan}.
PhyGenBench finds that generators often keep a physically acceptable outcome while the order of the key events in between is wrong \citep{2024_PhyGenBench_Meng}.
PhyCoBench and T2VPhysBench score physical coherence over the motion, rather than only the final appearance \citep{2025_PhyCoBench_Chen,2025_T2VPhysBench_Guo}.
PhysTrace and Physion-Eval localize the failure in time: a decision about the whole clip does not tell whether an intermediate window still follows the preceding motion \citep{2026_PhysTrace_Yoo,2026_PhysionEval_Zhang}.
CRONOS tests whether a video remains physically consistent after a counterfactual change to the visual condition \citep{2026_CRONOS_Begiristain}.
CausalCascade separates a future that looks plausible from one that follows the causal structure of an intervention \citep{2026_CausalCascade_Li}.
PVBench scores plausibility with object-level physical measurements \citep{2026_PVBench_Chen}.
PhysVid names a local violation in a negative text prompt used to steer a generator \citep{2026_PhysVid_Pathak}.
For training, CounterPhys adds counterfactual videos of the same scene, so both an incorrect outcome and an incorrect detail during an otherwise reasonable interaction are explicit counterparts. Table~\ref{tab:related-compare} compares CounterPhys with these benchmarks, starting from the counterfactual design.
\begin{table*}[t]
\centering
\small
\caption{\textbf{Comparison with representative physical-reasoning benchmarks.}
CounterPhys jointly evaluates counterfactuals, everyday scenes, property effects, occluded interaction, phenomena beyond basic principles, and same-start options.}

\label{tab:related-compare}
\footnotesize
\setlength{\tabcolsep}{6pt}
\renewcommand{\arraystretch}{1}
\begin{tabular*}{\textwidth}{@{\extracolsep{\fill}}lcccccc@{}}
\toprule
& Counterfactual
& Naturalistic Scenes
& Property effect
& Occluded interaction
& Diverse phenomena
& Same-start options \\
\midrule
QuantiPhy~\citep{2026_QuantiPhy_Li} & -- & -- & -- & -- & \cmark & -- \\
Physion++~\citep{2023_PhysionPP_Tung} & -- & -- & \cmark & -- & \cmark & -- \\
PhysicsMind~\citep{2026_PhysicsMind_Mak} & -- & -- & \cmark & -- & \cmark & -- \\
PhysBench~\citep{2025_PhysBench_Chow} & -- & \cmark & \cmark & -- & \cmark & -- \\
PhyGenBench~\citep{2024_PhyGenBench_Meng} & -- & \cmark & \cmark & -- & \cmark & -- \\
CLEVRER~\citep{2020_CLEVRER_Yang} & \cmark & -- & -- & -- & -- & -- \\
GRASP Level~2~\citep{2024_GRASP_Jassim} & \cmark & -- & -- & \cmark & -- & -- \\
IntPhys~2~\citep{2025_IntPhys2_Bordes} & \cmark & -- & -- & \cmark & -- & -- \\
InPhyRe~\citep{2026_InPhyRe_Sreekumar} & \cmark & -- & -- & -- & \cmark & -- \\
CoPhy~\citep{2020_CoPhy_Baradel} & \cmark & -- & \cmark & -- & \cmark & -- \\
PhysVista~\citep{2026_PhysVista_Peng} & \cmark & \cmark & \cmark & -- & \cmark & -- \\
CRONOS~\citep{2026_CRONOS_Begiristain} & \cmark & \cmark & \cmark & \cmark & -- & -- \\
\midrule
\textbf{CounterPhys (Ours)} & \cmark & \cmark & \cmark & \cmark & \cmark & \cmark \\
\bottomrule
\end{tabular*}
\end{table*}
\section{CounterPhys}
\label{sec:counterphys}
CounterPhys evaluates physical understanding through controlled counterfactual video continuations across $1{,}000$ instances ($100$ per scenario, $5{,}000$ candidate videos in total). The five candidate videos in each instance share the same pre-interaction segment. One shows the physically valid ground-truth (GT) continuation and the other four show counterfactual distractors. The initial appearance and setup therefore provide no cues to the correct choice. Across all instances, CounterPhys jointly probes \textit{Intuitive Physical Causality} and \textit{Physical Process Consistency}.
\subsection{Scene and Physics Synthesis}
We construct ten physical scenario categories spanning rigid-body, multibody, non-contact field, optical, and fluid interactions (Fig.~\ref{fig:scenarios}C): \textit{Cart Ride}, \textit{Liquid Interaction}, \textit{Inclined Plane}, \textit{Magnetic Interaction}, \textit{Mirror Reflection}, \textit{Newton's Cradle}, \textit{Pendulum}, \textit{Planar Wall Collision}, \textit{Projectile Motion}, and \textit{Two-Body Collision}. Instantiated across $24$ diverse everyday environments with varied materials and surface properties, all scenes are simulated in a physics engine where object geometry, mass, friction, restitution, fluid viscosity, and magnetic fields are jointly parameterized. Unmodified forward simulations define the ground-truth continuations, ensuring that valid outcomes reflect physical laws rather than generative video priors.
\subsection{Query and Candidate Construction}
Each candidate clip begins with a shared pre-interaction segment featuring dynamic camera motion, allowing observers to infer 3D scene layout, object configurations, and initial kinematics before the key interaction unfolds. Formally, for instance $i$ with physical parameters $\boldsymbol{\theta}_i$, all five candidates $k \in \{1,\ldots,5\}$ share an identical pre-interaction trajectory up to the branching time $t_0$ and diverge under forward simulation $\mathcal{F}$ thereafter:
\begin{equation}
  \mathbf{Z}^{(k)}_{i,0:t_0} = \mathbf{Z}^{\mathrm{GT}}_{i,0:t_0}, \quad
  \mathbf{Z}^{(k)}_{i,t+\Delta t} = \mathcal{F}_{\mathcal{I}_{i,k}}\!\left(\mathbf{Z}^{(k)}_{i,t};\,\boldsymbol{\theta}_i\right), \quad t \ge t_0,
  \label{eq:branching}
\end{equation}
where $\mathbf{Z}_{i,t}$ denotes the full 3D physical and camera state. Beyond $t_0$, the ground-truth candidate $k_i^{\star}$ evolves without perturbation ($\mathcal{I}_{i,k_i^{\star}}=\varnothing$), whereas the four distractors inject controlled counterfactual interventions $\mathcal{I}_{i,k}$ at distinct temporal stages (Fig.~\ref{fig:scenarios}B). Option letters (`A`--`E`) are assigned via seeded random shuffling, yielding a balanced ground-truth distribution across positions.
\subsection{Distractor Design and Quality Control}
We characterize each of the $4{,}000$ counterfactual distractors by \textit{how} we modify the simulation and \textit{which} physical law the resulting motion violates. At the intervention level (Fig.~\ref{fig:scenarios}A), the four categories are \textit{Motion Dynamics Violations} ($43.5\%$), \textit{Physical Outcome Violations} ($30.4\%$), \textit{Spatial and Visual Consistency Violations} ($14.7\%$), and \textit{Temporal Evolution Violations} ($11.4\%$). We apply these perturbations at five stages ranging from pre-contact motion and initial impact to later evolution (Fig.~\ref{fig:scenarios}B). Because a single perturbation can affect multiple observable quantities, these four categories serve as a generative framework rather than mutually exclusive diagnostic labels.
For the error analysis, we assign each distractor a primary physical mechanism $\mu(i,k) \in \mathcal{D}$. We group the thirteen mechanisms into two evaluation dimensions (Table~\ref{tab:dimension_results}). \textit{Intuitive Physical Causality} covers inertial response, momentum transfer, collision response, contact constraints, buoyancy--density response, and magnetic force response; \textit{Physical Process Consistency} covers temporal response, trajectory evolution, kinematic perturbation, rotational dynamics, oscillation and damping, fluid dynamics, and mirror correspondence. For each instance, four distractors are sampled from scenario-specific pools to test both immediate interaction outcomes and localized perturbations whose consequences propagate through subsequent motion (implementation details appear in the Appendix).
We generate prompts from structured scene metadata. The physical context $c_i$ usually specifies only the materials of the objects and surfaces. Observers must infer initial velocities, impact geometry, and camera motion from the rendered videos $\mathbf{V}^{(k)}_i = \Pi_{\mathrm{cam}}(\mathbf{Z}^{(k)}_{i,0:T})$. Quantitative parameters are included in $c_i$ only when visually ambiguous yet physically decisive, such as specifying object and fluid densities in \textit{Liquid Interaction} to disambiguate buoyancy regimes. Identical inputs are presented to models and humans to select the physically consistent continuation:
\begin{equation}
  \hat{k}_{m,i} = \operatorname*{arg\,max}_{k \in \{1,\ldots,5\}} \; \mathcal{M}_m\!\left(k \;\middle|\; \big\{\Pi_{\mathrm{cam}}(\mathbf{Z}^{(j)}_{i,0:T})\big\}_{j=1}^{5},\, c_i\right).
  \label{eq:task}
\end{equation}
For each instance, we automatically check that the simulation remains stable, contacts occur as intended, events remain visible as the camera moves, and motion is continuous at $t_0$. Scenario-specific checks also cover mirror symmetry and rigid--fluid coupling. All scene configurations and random seeds are preserved for full reproducibility.

\section{Experiments}
\label{sec:experiments}
\begin{table*}[t]
\centering
\caption{Overall accuracy (\%) across models on the unified CounterPhys benchmark and its physical scenario categories.}
\label{tab:eval_results}
\definecolor{swjointband}{RGB}{238,238,238}
\definecolor{swjointoverall}{RGB}{240,246,252}
\scriptsize
\setlength{\tabcolsep}{2pt}
\renewcommand{\arraystretch}{1}
\begin{tabular*}{\textwidth}{
@{\extracolsep{\fill}}
l
*{10}{c}
>{\columncolor{swjointoverall}}c
@{}
}
\toprule
\textbf{Model}
& \shortstack[c]{\textbf{Cart}\\\textbf{Ride}}
& \shortstack[c]{\textbf{Liquid}\\\textbf{Interaction}}
& \shortstack[c]{\textbf{Inclined}\\\textbf{Plane}}
& \shortstack[c]{\textbf{Magnetic}\\\textbf{Interaction}}
& \shortstack[c]{\textbf{Mirror}\\\textbf{Reflection}}
& \shortstack[c]{\textbf{Newton's}\\\textbf{Cradle}}
& \textbf{Pendulum}
& \shortstack[c]{\textbf{Planar Wall}\\\textbf{Collision}}
& \shortstack[c]{\textbf{Projectile}\\\textbf{Motion}}
& \shortstack[c]{\textbf{Two-Body}\\\textbf{Collision}}
& \textbf{Overall} \\
\midrule
Human Participants
& 93.8
& 81.2
& 68.8
& 93.8
& 92.3
& 100
& 100
& 100
& 75.0
& 100
& 90.6 \\
\midrule
\rowcolor{swjointband}
\multicolumn{12}{l}{\textit{Proprietary Models}} \\
GPT-6.1 Sol~\cite{openai2026gpt61}
&73.0 &\textbf{40.0} &57.0 &54.0 &82.0 &74.0 &66.0 &57.0 &41.0 &\textbf{82.0} &62.6 \\
GPT-6 Astra~\cite{openai2026gpt6}
&\textbf{91.0} &34.0 &\textbf{66.0} &\textbf{63.0} &\textbf{91.0} &\textbf{80.0} &\textbf{77.0} &\textbf{64.0} &36.0 &80.0 &\textbf{68.2} \\
GPT-6 Sol~\cite{openai2026gpt6sol}
&29.0 &21.0 &34.0 &56.0 &54.0 &38.0 &25.0 &34.0 &40.0 &58.0 &38.9 \\
Claude Fable 5.2~\cite{anthropic2026fable52}
&76.0 &37.0 &49.0 &23.0 &78.0 &74.0 &62.0 &\textbf{64.0} &\textbf{46.0} &78.0 &58.7 \\
Claude Sonnet 5.5~\cite{anthropic2026sonnet55}
&22.0 &27.0 &22.0 &8.0 &36.0 &48.0 &25.0 &26.0 &27.0 &36.0 &27.7 \\
Claude Opus 5.5~\cite{anthropic2026claude55}
&29.0 &33.0 &27.0 &18.0 &53.0 &37.0 &29.0 &47.0 &36.0 &46.0 &35.5 \\
Muse Wonder~\cite{meta2026musewonder}
&7.0 &22.0 &22.0 &21.0 &37.0 &26.0 &7.0 &28.0 &28.0 &30.0 &22.8 \\
Gemini 4 Argon~\cite{google2026gemini4argon}
&22.0 &32.0 &26.0 &26.0 &30.0 &32.0 &11.0 &33.0 &39.0 &40.0 &29.1 \\
\midrule
\rowcolor{swjointband}
\multicolumn{12}{l}{\textit{Open-Weight Models}} \\
Ling 3.2 Flash~\cite{inclusionai2026ling32}
&20.0 &11.0 &20.0 &27.0 &19.0 &21.0 &18.0 &19.0 &27.0 &11.0 &19.3 \\
Hy4~\cite{tencent2026hy4}
&30.0 &30.0 &39.0 &25.0 &30.0 &30.0 &15.0 &28.0 &30.0 &38.0 &29.5 \\
Kimi K3.1 Pro~\cite{moonshot2026kimik31}
&31.0 &23.0 &35.0 &13.0 &34.0 &29.0 &35.0 &30.0 &35.0 &37.0 &30.2 \\
DeepSeek V4.1 Flash~\cite{xu2026deepseekv41}
&19.0 &17.0 &17.0 &29.0 &19.0 &15.0 &17.0 &22.0 &23.0 &23.0 &20.1 \\
Qwen3.8 Max~\cite{qwen2026qwen38}
&8.0 &23.0 &26.0 &40.0 &40.0 &31.0 &20.0 &23.0 &39.0 &51.0 &30.1 \\
Qwen3.8 27B~\cite{qwen2026qwen3827b}
&19.0 &11.0 &21.0 &25.0 &23.0 &25.0 &21.0 &20.0 &26.0 &23.0 &21.4 \\
Qwen3-VL 4B~\cite{bai2025qwen3vl}
&23.0 &14.0 &8.0 &13.0 &10.0 &15.0 &16.0 &10.0 &6.0 &1.0 &11.6 \\
Qwen3-VL 8B~\cite{bai2025qwen3vl}
&23.0 &8.0 &14.0 &28.0 &18.0 &29.0 &8.0 &15.0 &20.0 &19.0 &18.2 \\
Qwen3-VL 32B~\cite{bai2025qwen3vl}
&9.0 &22.0 &11.0 &18.0 &7.0 &15.0 &12.0 &15.0 &26.0 &7.0 &14.2 \\
RynnBrain1.1 9B~\cite{li2026rynnbrain11}
&20.0 &18.0 &21.0 &23.0 &17.0 &20.0 &20.0 &18.0 &25.0 &17.0 &19.9 \\
HY-Embodied-VLM-1.0~\cite{wang2026hyembodied}
&20.0 &14.0 &20.0 &27.0 &20.0 &20.0 &20.0 &20.0 &20.0 &20.0 &20.1 \\
Cosmos-Reason2 32B~\cite{nvidia2025cosmosreason2}
&9.0 &8.0 &22.0 &23.0 &15.0 &17.0 &19.0 &21.0 &22.0 &17.0 &17.3 \\
Cosmos3 Nano~\cite{nvidia2026cosmos3}
&26.0 &17.0 &20.0 &29.0 &28.0 &23.0 &19.0 &13.0 &19.0 &39.0 &23.3 \\
Cosmos3 Super~\cite{nvidia2026cosmos3}
&16.0 &12.0 &33.0 &38.0 &20.0 &25.0 &18.0 &24.0 &25.0 &23.0 &23.4 \\
\bottomrule
\end{tabular*}
\end{table*}

\begin{table*}[t]
\centering
\caption{\textbf{Distractor selection rate (\%) $\downarrow$ across physical mechanisms.} Each value represents the percentage of candidate distractors associated with a specific primary physical mechanism that a model erroneously selected (lower values indicate stronger resistance to physical hallucinations). Each distractor is exclusively mapped to one primary mechanism.}
\label{tab:dimension_results}
\definecolor{swjointband}{RGB}{238,238,238}
\scriptsize
\setlength{\tabcolsep}{3.0pt}
\renewcommand{\arraystretch}{0.95}
\begin{tabular*}{\textwidth}{
@{\extracolsep{\fill}}
l
*{6}{c}
@{\hspace{7pt}}
*{7}{c}
@{}
}
\toprule
& \multicolumn{6}{c}{\textbf{Intuitive Physical Causality}}
& \multicolumn{7}{c}{\textbf{Physical Process Consistency}} \\
\cmidrule(lr){2-7}
\cmidrule(lr){8-14}
\textbf{Model}
& INER & MOM & COLL & CONT & BUOY & MAG
& TEMP & TRAJ & KIN & ROT & OSC & FLUID & MIRR \\
\midrule
\rowcolor{swjointband}
\multicolumn{14}{l}{\textit{Top-Performing Proprietary \& Open-Weight Models}} \\
GPT-6 Astra~\cite{openai2026gpt6}
& 4.3 & 0.9 & 9.8 & 1.8 & 21.2 & 9.2
& 4.0 & 6.1 & 3.5 & 32.1 & 11.1 & 20.4 & 2.1 \\
GPT-6.1 Sol~\cite{openai2026gpt61}
& 3.0 & 0.9 & 9.9 & 7.3 & 27.3 & 11.5
& 5.9 & 10.4 & 6.3 & 33.2 & 14.3 & 12.6 & 2.5 \\
Claude Fable 5.2~\cite{anthropic2026fable52}
& 6.7 & 0.0 & 12.2 & 5.5 & 27.3 & 19.2
& 3.5 & 10.4 & 5.3 & 21.9 & 20.1 & 14.6 & 6.2 \\
GPT-6 Sol~\cite{openai2026gpt6sol}
& 6.1 & 12.1 & 14.7 & 14.7 & 27.3 & 11.0
& 13.5 & 17.4 & 15.0 & 23.5 & 32.8 & 20.4 & 8.8 \\
Claude Opus 5.5~\cite{anthropic2026claude55}
& 7.9 & 11.2 & 16.6 & 12.8 & 45.5 & 20.5
& 10.8 & 13.0 & 14.7 & 22.5 & 33.6 & 9.7 & 11.2 \\
Gemini 4 Argon~\cite{google2026gemini4argon}
& 8.5 & 27.1 & 16.7 & 10.1 & 30.3 & 18.5
& 9.3 & 23.5 & 20.7 & 16.6 & 30.3 & 23.3 & 18.8 \\
\midrule
Kimi K3.1 Pro~\cite{moonshot2026kimik31}
& 16.5 & 27.1 & 17.8 & 16.5 & 33.3 & 21.8
& 13.8 & 19.1 & 14.6 & 15.5 & 23.0 & 20.4 & 15.4 \\
Hy4~\cite{tencent2026hy4}
& 16.5 & 3.7 & 16.7 & 31.2 & 24.2 & 18.8
& 15.7 & 19.1 & 18.3 & 15.5 & 20.9 & 14.6 & 20.8 \\
Cosmos3 Super~\cite{nvidia2026cosmos3}
& 16.5 & 20.6 & 18.7 & 22.9 & 27.3 & 15.5
& 16.7 & 16.5 & 21.9 & 19.8 & 19.7 & 20.4 & 22.5 \\
\bottomrule
\end{tabular*}
\vspace{2pt}
\begin{minipage}{\textwidth}
\footnotesize
\textit{Abbreviations:}
INER = Inertial Response ($N=164$);
MOM = Momentum Transfer ($N=107$);
COLL = Collision Response ($N=951$);
CONT = Contact Constraints ($N=109$);
BUOY = Buoyancy--Density Response ($N=33$);
MAG = Magnetic Force Response ($N=400$);
TEMP = Temporal Response ($N=594$);
TRAJ = Trajectory Evolution ($N=115$);
KIN = Kinematic Perturbation ($N=749$);
ROT = Rotational Dynamics ($N=187$);
OSC = Oscillation and Damping ($N=244$);
FLUID = Fluid Dynamics ($N=103$);
MIRR = Mirror Correspondence ($N=240$).
$N$ denotes the total number of candidate distractor instances for each mechanism across the evaluation set.
\end{minipage}
\end{table*}
\noindent\textbf{Setup.}
We evaluate 22 multimodal models (8 proprietary and 14 open-weight) on all $1{,}000$ CounterPhys instances. These include general VLMs, embodied agents, and world models. Four human experts evaluate a stratified subset of $160$ instances and provide written rationales for their choices ($90.6\%$ accuracy). Invalid option responses are scored as incorrect in overall accuracy (Table~\ref{tab:eval_results}; full breakdowns in the Appendix). For mechanism-level diagnosis (Table~\ref{tab:dimension_results}), we compute the distractor selection rate $R_{m,d}$ of model $m$ on mechanism $d \in \mathcal{D}$ over the evaluation set:
\begin{equation}
  R_{m,d} = \frac{\sum_{i=1}^{N}\sum_{k \neq k_i^{\star}} \mathbb{I}\!\left[\mu(i,k)=d \,\wedge\, \hat{k}_{m,i}=k\right]}{\sum_{i=1}^{N}\sum_{k \neq k_i^{\star}} \mathbb{I}\!\left[\mu(i,k)=d\right]}.
  \label{eq:selection_rate}
\end{equation}
\noindent\textbf{Accuracy by Model Variant, Scale, and Pretraining.}
A $22.4$-point gap separates the strongest model, GPT-6 Astra ($68.2\%$), from human participants ($90.6\%$ on the stratified subset, with $100\%$ accuracy in four scenarios, Table~\ref{tab:eval_results}). Across the evaluated models, performance differences align more closely with reasoning capability than with parameter scale or domain-specific pretraining. Within both the GPT-6 and Claude families, reasoning-oriented model variants outperform their less reasoning-intensive counterparts by more than $23$ percentage points, reaching the $58.7\%$--$68.2\%$ range. By contrast, most open-weight models remain near the $20.0\%$ chance baseline, with only three leading models reaching approximately $30\%$. Dedicated embodied and world-model pretraining (e.g., Cosmos, HY-Embodied, and RynnBrain) does not consistently translate into stronger counterfactual verification, nor does increased parameter scale within the evaluated VLM families (Qwen3-VL 4B--32B; Cosmos3 Nano--Super). These comparisons suggest a role for multi-step reasoning about physical constraints, although they do not isolate its effect from other differences between model variants.
\noindent\textbf{Lower Accuracy on Liquid Interaction and 3D Projectile Motion.}
For discrete interactions (\textit{Mirror Reflection}, \textit{Two-Body Collision}, \textit{Cart Ride}, and \textit{Newton's Cradle}), accuracy for the three highest-scoring models ranges from $73.0\%$ to $91.0\%$. Accuracy is lower when outcomes depend on continuous fluid drag and buoyancy (\textit{Liquid Interaction}, $34.0\%$--$40.0\%$) or unconstrained 3D rebounds (\textit{Projectile Motion}, $36.0\%$--$46.0\%$). On \textit{Magnetic Interaction}, all three Claude models score lower than the GPT-6 variants. Fable's responses suggest that it sometimes fails to identify the magnet in the scene.
\noindent\textbf{Distractor Selection for Translational and Rotational Motion.}
For the three highest-scoring models, distractor selection rates are below $7.5\%$ for \textit{momentum transfer}, \textit{inertial response}, \textit{contact constraints}, \textit{temporal response}, \textit{kinematic perturbation}, and \textit{mirror correspondence} (Table~\ref{tab:dimension_results}). The two strongest GPT-6 models select nearly one third of the \textit{rotational dynamics} distractors they encounter and also make frequent errors in \textit{buoyancy--density response}, \textit{oscillation and damping}, and \textit{fluid dynamics}. One possible explanation is that ruling out obvious trajectory errors leaves a choice between clips that differ only in a subtle cue such as spin. For example, a model that eliminates three distractors and guesses between the correct clip and a reverse-spin clip will select the latter half the time. The selection rate therefore depends in part on the other options presented.

\section{Diagnostic Analysis of Reasoning Failures}
\label{sec:analysis}

\begin{figure*}[t]
    \centering
    \includegraphics[width=0.9\textwidth]{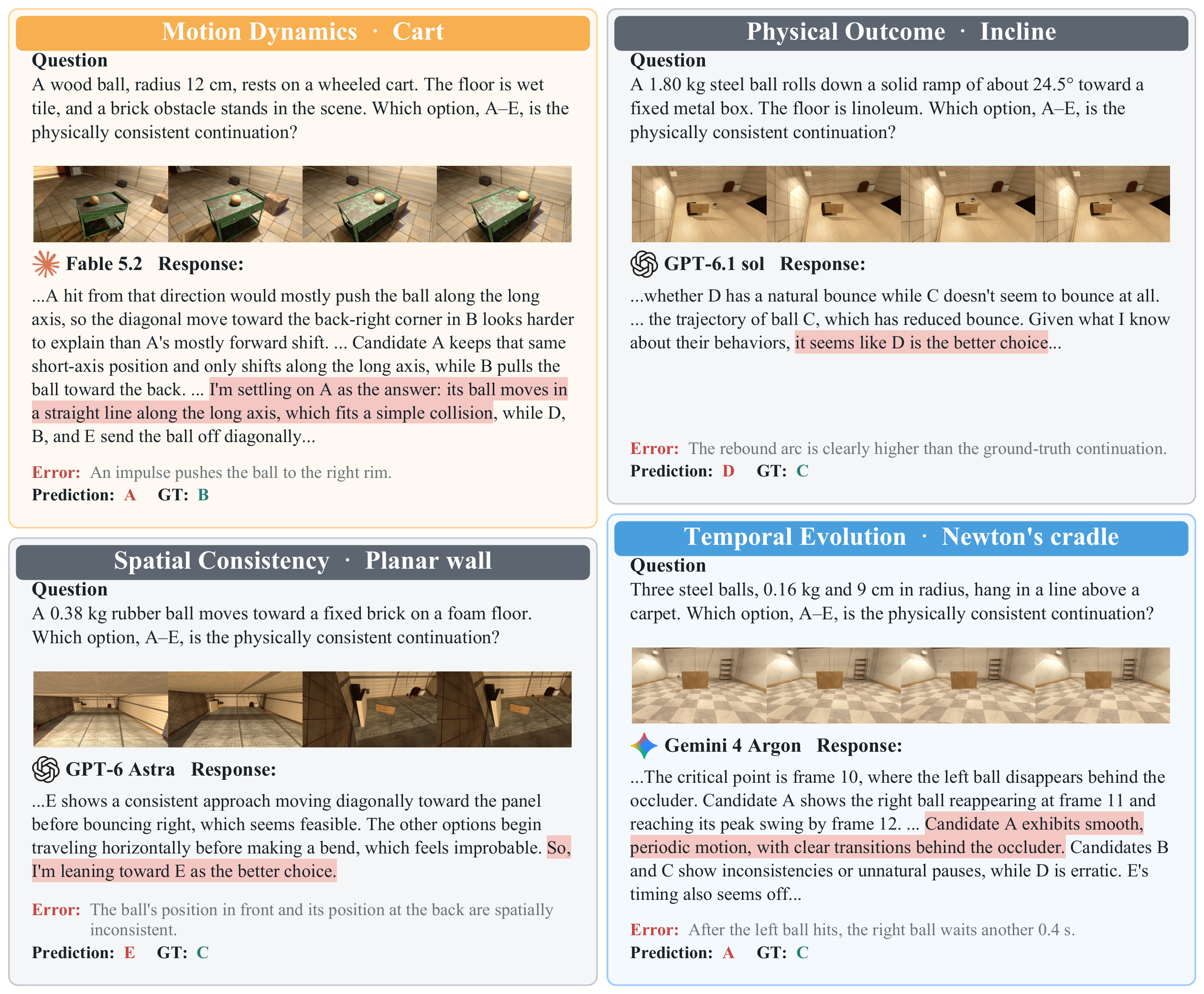}
    \caption{
    Qualitative examples of model reasoning failures across four physical scenarios and their associated mechanisms: lateral impact impulse under \textit{kinematic perturbation} (\textbf{top-left}), exaggerated rebound under \textit{collision response} (\textbf{top-right}), occluded object replacement under \textit{kinematic perturbation} (\textbf{bottom-left}), and delayed cross-cradle transfer under \textit{momentum transfer} (\textbf{bottom-right}). Highlighted spans mark the statements that reveal each model's acceptance of the counterfactual continuation.
    }
    \label{fig:qualitative_failures}
\end{figure*}

We compare the responses of GPT-6 Astra, GPT-6.1 Sol, Claude Fable 5.2, and Gemini 4 Argon with human rationales (Figure~\ref{fig:qualitative_failures}). Even when models state the relevant physical principle correctly, their explanations often rely on assumptions that the video does not support. We identify three recurring patterns.

\noindent\textbf{Reinterpreting Scene Constraints.}
When a candidate shows smooth motion that violates a scene constraint, models often accept it by changing their assumptions about the direction of causation, the material, or the path of an occluded object.
\begin{itemize}
    \item \textit{Rewriting causal and material premises:} On the cart task in Figure~\ref{fig:qualitative_failures} (\textbf{top-left}), Fable correctly states that the ball should lag behind as the cart accelerates and continue forward upon impact. Yet it selects a path with a lateral impulse, suggesting that ``the crate may have slid into the cart'' and describing the straight roll as ``a simple collision.'' In a liquid interaction, the prompt and the color of the liquid provide cues to its type and density. When a sphere bounces on the orange liquid, Astra interprets the liquid as a solid support (``a rigid box where ball B rests on top'') to conclude that ``bouncing on the box is correct.'' Fable selects $19.2\%$ of \textit{magnetic force response} distractors and achieves $23.0\%$ accuracy on magnetic scenes. It mentions a magnet in $16.0\%$ of readable traces, compared with $78.7\%$ for Astra. Fable treats the red--blue bar as an inert ``block'' and favors paths that ignore the magnetic field but ``decelerate smoothly.'' Human experts identified the bar as a magnet and ruled out paths inconsistent with the magnetic force.
    \item \textit{Overlooking spatial and temporal discontinuities:} Smooth post-occlusion motion also masks discontinuities in 3D position, identity, and timing. As the camera advances in Figure~\ref{fig:qualitative_failures} (\textbf{bottom-left}), the original ball from the far side wall disappears, and another enters from a shifted 3D location: Astra accepts this spliced path as ``a consistent approach moving diagonally toward the panel,'' while Fable recognizes that the ball’s position was different from before yet speculates it sat ``off-screen to the right or ... hidden behind the cabinet'' to justify ``continuous motion.'' In similar cases, human experts used the term "teleport" to describe the abrupt change in position and rejected those options. In $28$ of its $29$ \textit{momentum transfer} errors, Argon selects the distractor with a $0.4\,\text{s}$ cross-cradle delay ($28/68$, $41.2\%$; Figure~\ref{fig:qualitative_failures}, \textbf{bottom-right}), describing the transitions as ``smooth'' without noting the delay. Argon also selects $18.8\%$ of the distractors for \textit{mirror correspondence}. Human participants used terms such as "delay," "stop," and "faster speed" to point out inconsistencies in time and space.
\end{itemize}

\noindent\textbf{Errors in Depth and Motion Perception.}
Across occluded and oblique views, model responses often prioritize apparent image-plane geometry over the depth ordering, surface orientations, and motion-plane constraints required for physically consistent 3D motion:
\begin{itemize}
    \item \textit{Conflating 2D overlap with 3D interpenetration:} Models sometimes mistake 2D overlap for interpenetration even when an object has room to pass behind an obstacle. On planar-wall scenes where the ground-truth ball rolls straight behind a suspended plank, GPT-6.1 Sol rejects it as ``passing through the plank'' and selects a downward mid-flight \textit{kinematic perturbation} ($25.0\%$, $10/40$), alongside errors on occluded lateral shifts ($15.6\%$, $7/45$). Similarly, Astra and GPT-6.1 Sol dismiss valid projectile paths behind blocks as ``moving through the block.'' Across the four evaluated models, crate-side sliding distractors are selected at rates ranging from $16.7\%$ to $22.2\%$. Fable also rejects a valid pendulum swing behind a block's edge as having ``penetrated the block.''
    \item \textit{Misreading 3D surface normals and motion planes:} Under oblique viewpoints, models fit 2D pixel slopes rather than 3D geometry. On planar-wall distractors with a significant reflection error, the top three models select $19.4\%$--$30.6\%$ of cases ($N=36$) by matching 2D floor-line slopes rather than wall normals, and Fable misestimates the wall angle by $20^\circ$--$30^\circ$ and infers secondary collisions with the planks that do not occur in the scene. On inclined exits with a $30^\circ$ lateral bend ($N=60$), Fable ($28.3\%$) and Argon ($50.0\%$) endorse the bent path for its steady 2D slope, while on out-of-plane swings ($15.1\%$--$19.6\%$ for Argon), GPT-6.1 Sol attributes the visual shortening of the oscillation trajectory to a "camera perspective issue," rather than recognizing that the plane of oscillation has actually shifted. Human participants correctly distinguish the change in the plane of oscillation from the effect of camera perspective.
\end{itemize}

\noindent\textbf{Preference for Salient Motion and Errors in Rotation.}
Across dissipative, fluid, and rotational mechanisms, models favor pronounced visual changes over valid damping or equilibrium, while neglecting rotational consistency beyond trajectories:
\begin{itemize}
    \item \textit{Damping and equilibrium:} Models prefer salient motion over damped or static states. In \textit{collision response}, GPT-6.1 Sol dismisses damped incline rebounds as ``reduced bounce'' in favor of an inflated arc (Figure~\ref{fig:qualitative_failures}, \textbf{top-right}), Astra labels a valid damped bounce ``an unnatural downward shift,'' and GPT-6.1 Sol favors premature cart-ball rolling over pre-impact stasis as ``driven by the inertia.'' In \textit{fluid dynamics}, despite cues identifying viscous oil, Fable misreads the medium as ``water'' and picks a delayed-drag distractor because ``a deep plunge and then resurfacing halfway matches the timing,'' rejecting the rapidly damped ground truth. In \textit{oscillation and damping}, undamped oscillations of the inner balls in Newton's cradle are the most frequently selected distractor subtype ($85/332$ evaluations), as models compare outer swings while overlooking interior rest states.
    \item \textit{Prioritizing translational motion over rotational consistency:} Models evaluate center-of-mass paths without checking spin compatibility. Astra selects flight-altering projectile backspin in $63.6\%$ of cases ($28/44$) as ``a natural collision,'' and when reverse spin is injected onto an unchanged trajectory, the top three models still select $22.4\%$--$29.4\%$ of cases ($N=143$), reaching $38.1\%$--$50.0\%$ on pendulums ($N=42$). On a planar-wall rebound instance where all three frontier models pick the reverse-spinning option, Astra rejects the ground truth because its pole-facing patch ``slides without rotation'' and concludes that the reverse-spinning ball ``rotates correctly.'' Astra tracks the surface marking but does not check whether the direction of spin is consistent with the ball's motion after impact, the contact geometry, and friction.
\end{itemize}

\noindent\textbf{Comparison of Human and Model Rationales.}
Human participants achieve $90.6\%$ accuracy on the stratified subset of $160$ instances. Their rationales often cite specific violations of scene constraints, including interpenetration, premature motion, transfer delays, and broken mirror symmetry. Models often cite smooth rolling, high bounces, or deep plunges to justify their choices (Figure~\ref{fig:qualitative_failures}). In these examples, the motion appears plausible in isolation but conflicts with the boundary conditions, timing, or direction of spin observed in the scene.
\section{Limitations \& Future Work}

CounterPhys relies on physics simulation to ensure identical initial states and controlled, mechanism-level interventions. It remains unclear how well the results generalize to natural videos, where initial conditions and interventions are harder to control. Our current scenarios primarily cover rigid bodies, fluids, magnetic interactions, and planar mirrors, with limited coverage of deformable materials and articulated mechanisms.

The simulator specifies physical parameters that are only partly observable in the clips. For example, knowing the surface material may help an observer judge a rebound without determining its exact height. Independent judgments of which continuations are plausible could help identify ambiguous cases. Brief violations, such as a delay in momentum transfer, may also be difficult to detect when frames are sampled sparsely. Comparing the same clips at different sampling rates would help quantify this effect.

Future work will extend CounterPhys to more diverse physical systems, real-to-sim evaluation, and the assessment of physically coherent future trajectories generated by world models.

\section{Conclusion}
\label{sec:conclusion}

We introduced \textbf{CounterPhys}, a controlled counterfactual video benchmark comprising $1{,}000$ instances and $5{,}000$ candidate continuations sharing identical initial states, spanning ten everyday physical scenarios and thirteen underlying mechanisms. It jointly evaluates \textit{Intuitive Physical Causality} and \textit{Physical Process Consistency}. Benchmarking $22$ vision-language, embodied, and world models against human participants, who achieve $90.6\%$ accuracy, reveals a substantial capability gap: even the strongest reasoning model reaches only $68.2\%$, while most open-weight and world models remain close to chance. Fine-grained mechanism and reasoning-trace analyses show that, despite relative competence in simple rigid-body motion, frontier models struggle with fluid drag, 3D ballistics, occlusion depth ordering, damping and equilibrium, and rotational consistency. In several cases, models justify their choices by describing how smooth the motion looks, even when it violates a physical constraint. By holding the initial state fixed and varying the continuation, CounterPhys can help identify which constraints multimodal, embodied, and world models fail to check.

\section*{Human Data Ethics}
Before the human evaluation, participants were told the expected duration and the possible risks of fatigue and dry eyes, and informed consent was obtained.
Participants were compensated for taking part.
The recorded data are the selected option and a written rationale about the physical evidence in simulated videos.
They contain no personally identifiable or sensitive information, nothing from which further personal attributes could be inferred, and no record of gender, race, sexuality, or other protected characteristics.
The task does not classify people or predict personal characteristics such as mental health.
The study was not submitted for ethics-committee review, as it is limited to judgments of simulated videos and does not collect personal data.

\newpage
\section*{LLM Usage Statement}
Large language models (e.g., ChatGPT) were used exclusively as an auxiliary tool for language editing, manuscript refinement, citation formatting, and preliminary brainstorming. All experimental designs, quantitative analyses, and scientific interpretations were independently conducted and verified by the authors. The authors have thoroughly reviewed the final manuscript and take full responsibility for all scientific claims, citations, and content presented in this work.

{
    \linespread{0.97}\small
    \bibliographystyle{ieeenat_fullname}
    \bibliography{main}
}

\clearpage
\onecolumn
\appendix
\setcounter{figure}{0}
\setcounter{table}{0}
\renewcommand{\thefigure}{S\arabic{figure}}
\renewcommand{\thetable}{S\arabic{table}}
\renewcommand{\figurename}{Fig.}
\renewcommand{\tablename}{Table}

\section*{Appendix Contents}
\startcontents[appendix]
\begingroup
\titlecontents{section}[1.8em]
  {\addvspace{9pt}\normalsize\bfseries}
  {\contentslabel{1.8em}}{}
  {\titlerule*[0.5pc]{.}\contentspage}
\titlecontents{subsection}[4.2em]
  {\addvspace{5pt}\normalsize}
  {\contentslabel{2.4em}}{}
  {\titlerule*[0.5pc]{.}\contentspage}
\printcontents[appendix]{}{1}[2]{}
\endgroup
\clearpage

\begingroup
\begingroup
\section{Benchmark and Evaluation Details}
\label{app:benchmark_evaluation}
\raggedbottom
\clubpenalty=10000
\widowpenalty=10000

\subsection{Data Construction Details}
\label{app:data_construction}

\noindent\textbf{Scene synthesis and shared-prefix branching.}
CounterPhys comprises $1{,}000$ multi-choice video instances ($100$ per physical scenario, $5{,}000$ candidate clips total) simulated in a physics engine across diverse indoor environments (\eg, airport concourse, classroom, dojo, dormitory, greenhouse, gymnasium, hospital, kindergarten, kitchen, laboratory, library, living room, museum, open office, parking garage, pool deck, restaurant, supermarket, tatami room, theater stage, warehouse, and workshop). Each scene jointly randomizes object materials (soccer ball, basketball, leather, rubber, plastic, wood, clay, polished iron, chrome steel), surface contact properties (friction and restitution coefficients), and scenario-specific physical parameters (ramp geometry, string length, fluid density/viscosity, magnetic dipole strength, or mirror pose).

To prevent initial-frame shortcuts, all five candidate clips $k \in \{1,\ldots,5\}$ of instance $i$ share the exact same physical and camera state over the pre-interaction prefix $0 \le t \le t_0$. Dynamic camera trajectories smoothly establish 3D layout, depth ordering, and initial velocity prior to $t_0$. After $t_0$, unmodified forward simulation defines the ground-truth continuation $k_i^{\star}$, while four counterfactual interventions sampled without replacement from scenario-specific pools produce the distractors.

\vspace{4pt}
\noindent\textbf{Automated quality control.}
Every candidate instance passes a five-stage automated verification pipeline before inclusion in CounterPhys:
\begin{itemize}[leftmargin=*, topsep=3pt, itemsep=3pt, parsep=0pt]
    \item \textit{Numerical stability}: trajectories are screened for NaN states, solver blow-ups, and unintended interpenetration in the ground-truth continuation.
    \item \textit{Intended interaction execution}: contact and proximity logs verify that the target physical event (\eg, impact, cradle strike, magnetic deflection, or fluid entry) occurs within the expected post-$t_0$ window.
    \item \textit{Camera visibility}: 3D bounding projections confirm that interacting objects remain inside the camera frustum before and after $t_0$ (outside intentional foreground-panel occlusions).
    \item \textit{Prefix continuity}: Frame-level pixel and simulation-state checks verify identical pre-$t_0$ content across all five options and detect discontinuities or rendering artifacts introduced during branching at $t_0$.
    \item \textit{Scenario-specific invariants}: dedicated checks verify planar reflection symmetry in \textit{Mirror Reflection} and rigid--fluid buoyancy/drag coupling in \textit{Liquid Interaction}.
\end{itemize}

\subsection{Dataset Statistics}
\label{app:dataset_statistics}

Across the ten scenarios, CounterPhys implements $103$ distinct counterfactual perturbation subtypes. At the broad construction level (Section~3.3 of the main paper), the $4{,}000$ distractors span \textit{Motion Dynamics Violations} ($1{,}738$, $43.5\%$), \textit{Physical Outcome Violations} ($1{,}217$, $30.4\%$), \textit{Spatial and Visual Consistency Violations} ($588$, $14.7\%$), and \textit{Temporal Evolution Violations} ($457$, $11.4\%$). Each subtype is deterministically mapped via $\mu(i,k) \in \mathcal{D}$ to one of $13$ primary physical mechanisms under \textit{Intuitive Physical Causality} (\texttt{INER}, \texttt{MOM}, \texttt{COLL}, \texttt{CONT}, \texttt{BUOY}, \texttt{MAG}) and \textit{Physical Process Consistency} (\texttt{TEMP}, \texttt{TRAJ}, \texttt{KIN}, \texttt{ROT}, \texttt{OSC}, \texttt{FLUID}, \texttt{MIRR}). Table~\ref{tab:suppl_scene_mech} reports the complete scenario-by-mechanism distribution.

Candidate option letters (\texttt{A}--\texttt{E}) are assigned by seeded random permutation, yielding a near-uniform ground-truth distribution: \texttt{A}: $194$ ($19.4\%$), \texttt{B}: $199$ ($19.9\%$), \texttt{C}: $199$ ($19.9\%$), \texttt{D}: $203$ ($20.3\%$), and \texttt{E}: $205$ ($20.5\%$).

\par\addvspace{8pt}
\noindent\begin{minipage}{\linewidth}
\captionsetup{type=table,skip=5pt}
\centering
\definecolor{swjointoverall}{RGB}{240,246,252}
\caption{\textbf{Scenario-by-mechanism distribution of CounterPhys distractors.} Counts of the $4{,}000$ counterfactual distractors ($100$ instances $\times$ $4$ distractors per scenario) mapped to each of the $13$ primary physical mechanisms, alongside the number of unique perturbation subtypes per scenario pool ($103$ subtypes in total). Mechanism abbreviations match Table~3 of the main paper.}
\label{tab:suppl_scene_mech}
\footnotesize
\setlength{\tabcolsep}{3.0pt}
\renewcommand{\arraystretch}{1.1}
\begin{tabular*}{\textwidth}{@{\extracolsep{\fill}} l c *{6}{c} @{\hspace{6pt}} *{7}{c} >{\columncolor{swjointoverall}}c @{}}
\toprule
& & \multicolumn{6}{c}{\textbf{Intuitive Physical Causality}} & \multicolumn{7}{c}{\textbf{Physical Process Consistency}} & \\
\cmidrule(lr){3-8} \cmidrule(lr){9-15}
\textbf{Scenario} & \textbf{Subtypes} & INER & MOM & COLL & CONT & BUOY & MAG & TEMP & TRAJ & KIN & ROT & OSC & FLUID & MIRR & \textbf{Total} \\
\midrule
Cart Ride             &  8 & 164 & --  & --  & -- & -- & --  &  54 & -- & 149 & 33 & --  & --  & --  & 400 \\
Liquid Interaction    & 18 & --  & --  & 106 & 16 & 33 & --  &  95 & 18 & --  & -- &  29 & 103 & --  & 400 \\
Inclined Plane        & 10 & --  & --  & 269 & -- & -- & --  & --  & -- & 110 & 21 & --  & --  & --  & 400 \\
Magnetic Interaction  & 12 & --  & --  & --  & -- & -- & 400 & --  & -- & --  & -- & --  & --  & --  & 400 \\
Mirror Reflection     & 14 & --  & --  & --  & -- & -- & --  & 111 & 49 & --  & -- & --  & --  & 240 & 400 \\
Newton's Cradle       &  7 & --  & 107 & --  & -- & -- & --  & 137 & -- &  73 & -- &  83 & --  & --  & 400 \\
Pendulum              &  7 & --  & --  & --  & -- & -- & --  & 124 & -- & 112 & 42 & 122 & --  & --  & 400 \\
Planar Wall Collision & 10 & --  & --  & 163 & 94 & -- & --  & --  & 49 &  66 & 28 & --  & --  & --  & 400 \\
Projectile Motion     &  8 & --  & --  & 208 & -- & -- & --  & --  & -- & 148 & 44 & --  & --  & --  & 400 \\
Two-Body Collision    &  9 & --  & --  & 207 & -- & -- & --  &  73 & -- &  91 & 19 &  10 & --  & --  & 400 \\
\midrule
\textbf{Total (1,000 instances)} & \textbf{103} & \textbf{164} & \textbf{107} & \textbf{953} & \textbf{110} & \textbf{33} & \textbf{400} & \textbf{594} & \textbf{116} & \textbf{749} & \textbf{187} & \textbf{244} & \textbf{103} & \textbf{240} & \textbf{4,000} \\
\bottomrule
\end{tabular*}
\vspace{3pt}
\begin{flushleft}
\footnotesize
\textit{Abbreviations:}
INER = Inertial Response;
MOM = Momentum Transfer;
COLL = Collision Response;
CONT = Contact Constraints;
BUOY = Buoyancy--Density Response;
MAG = Magnetic Force Response;
TEMP = Temporal Response;
TRAJ = Trajectory Evolution;
KIN = Kinematic Perturbation;
ROT = Rotational Dynamics;
OSC = Oscillation and Damping;
FLUID = Fluid Dynamics;
MIRR = Mirror Correspondence.
\end{flushleft}
\end{minipage}
\par\addvspace{8pt}

\clearpage
\subsection{Model Versions and Inference Settings}
\label{app:model_versions}

All 22 models are evaluated under deterministic decoding ($\text{temperature}=0.0$). Reasoning-capable proprietary models are evaluated with reasoning enabled. Table~\ref{tab:suppl_configs} lists the exact model identifier, reasoning setting, valid and invalid response counts across all $1{,}000$ benchmark instances, overall accuracy (matching Table~2 of the main paper), valid-only accuracy, and median per-instance latency. Across the $1{,}000$ instances, $21$ of the $22$ models produce $100\%$ valid option responses, while Qwen3.8 Max produces $3$ invalid responses ($30.1\%$ overall vs.\ $30.2\%$ valid-only).

\par\addvspace{8pt}
\noindent\begin{minipage}{\linewidth}
\captionsetup{type=table,skip=5pt}
\centering
\definecolor{swjointband}{RGB}{238,238,238}
\definecolor{swjointoverall}{RGB}{240,246,252}
\caption{\textbf{Model evaluation configurations, overall accuracy, and latency across all 22 models.} \textbf{Valid} and \textbf{Inv.} report valid and invalid option responses across the $1{,}000$ benchmark instances; \textbf{Overall (\%)} matches Table~2 of the main paper (scoring invalid responses as incorrect), \textbf{Val.\ Acc.\ (\%)} denotes accuracy over valid responses, and \textbf{Lat.\ (s)} is median latency per instance.}
\label{tab:suppl_configs}
\footnotesize
\setlength{\tabcolsep}{3.0pt}
\renewcommand{\arraystretch}{1.1}
\begin{tabular*}{\textwidth}{@{\extracolsep{\fill}} l l c c >{\columncolor{swjointoverall}}c c c @{}}
\toprule
\textbf{Model} & \textbf{Checkpoint / API Identifier} & \textbf{Valid} & \textbf{Inv.} & \textbf{Overall (\%)} & \textbf{Val. Acc. (\%)} & \textbf{Lat. (s)} \\
\midrule
\rowcolor{swjointband}
\multicolumn{7}{l}{\textit{Proprietary Models}} \\
GPT-6.1 Sol~\cite{openai2026gpt61} & \texttt{openai/gpt-6.1-sol} & 1000 & 0 & 62.6 & 62.6 & 15.8 \\
GPT-6 Astra~\cite{openai2026gpt6} & \texttt{openai/gpt-6-astra} & 1000 & 0 & \textbf{68.2} & \textbf{68.2} & 15.0 \\
GPT-6 Sol~\cite{openai2026gpt6sol} & \texttt{openai/gpt-6-sol} & 1000 & 0 & 38.9 & 38.9 & 14.1 \\
Claude Fable 5.2~\cite{anthropic2026fable52} & \texttt{anthropic/claude-fable-5.2} & 1000 & 0 & 58.7 & 58.7 & 33.9 \\
Claude Sonnet 5.5~\cite{anthropic2026sonnet55} & \texttt{anthropic/claude-sonnet-5.5} & 1000 & 0 & 27.7 & 27.7 & 23.5 \\
Claude Opus 5.5~\cite{anthropic2026claude55} & \texttt{anthropic/claude-opus-5.5} & 1000 & 0 & 35.5 & 35.5 & 23.8 \\
Muse Wonder~\cite{meta2026musewonder} & \texttt{meta/muse-wonder} & 1000 & 0 & 22.8 & 22.8 & 56.9 \\
Gemini 4 Argon~\cite{google2026gemini4argon} & \texttt{google/gemini-4-argon} & 1000 & 0 & 29.1 & 29.1 & 16.6 \\
\midrule
\rowcolor{swjointband}
\multicolumn{7}{l}{\textit{Open-Weight Models}} \\
Ling 3.2 Flash~\cite{inclusionai2026ling32} & \texttt{inclusionai/ling-3.2-flash} & 1000 & 0 & 19.3 & 19.3 & 38.0 \\
Hy4~\cite{tencent2026hy4} & \texttt{tencent/hy4} & 1000 & 0 & 29.5 & 29.5 & 15.0 \\
Kimi K3.1 Pro~\cite{moonshot2026kimik31} & \texttt{moonshotai/kimi-k3.1-pro} & 1000 & 0 & 30.2 & 30.2 & 7.9 \\
DeepSeek V4.1 Flash~\cite{xu2026deepseekv41} & \texttt{deepseek/deepseek-v4.1-flash-1017} & 1000 & 0 & 20.1 & 20.1 & 9.8 \\
Qwen3.8 Max~\cite{qwen2026qwen38} & \texttt{qwen/qwen3.8-max-0902} & 997 & 3 & 30.1 & 30.2 & 242.4 \\
Qwen3.8 27B~\cite{qwen2026qwen3827b} & \texttt{Qwen3.8-27B} & 1000 & 0 & 21.4 & 21.4 & 11.9 \\
Qwen3-VL 4B~\cite{bai2025qwen3vl} & \texttt{Qwen3-VL-4B-Instruct} & 1000 & 0 & 11.6 & 11.6 & 13.9 \\
Qwen3-VL 8B~\cite{bai2025qwen3vl} & \texttt{Qwen3-VL-8B-Instruct} & 1000 & 0 & 18.2 & 18.2 & 14.2 \\
Qwen3-VL 32B~\cite{bai2025qwen3vl} & \texttt{Qwen3-VL-32B-Instruct} & 1000 & 0 & 14.2 & 14.2 & 16.2 \\
RynnBrain1.1 9B~\cite{li2026rynnbrain11} & \texttt{RynnBrain1.1-9B} & 1000 & 0 & 19.9 & 19.9 & 11.7 \\
HY-Embodied-VLM-1.0~\cite{wang2026hyembodied} & \texttt{HY-Embodied-VLM-1.0} & 1000 & 0 & 20.1 & 20.1 & 7.3 \\
Cosmos-Reason2 32B~\cite{nvidia2025cosmosreason2} & \texttt{Cosmos-Reason2-32B} & 1000 & 0 & 17.3 & 17.3 & 14.2 \\
Cosmos3 Nano~\cite{nvidia2026cosmos3} & \texttt{Cosmos3-Nano} & 1000 & 0 & 23.3 & 23.3 & 8.8 \\
Cosmos3 Super~\cite{nvidia2026cosmos3} & \texttt{Cosmos3-Super} & 1000 & 0 & 23.4 & 23.4 & 24.0 \\
\bottomrule
\end{tabular*}
\end{minipage}
\par\addvspace{8pt}

\subsection{Input Prompts}
\label{app:input_prompts}

Each query presents the five candidate video clips explicitly labeled \texttt{A} through \texttt{E}, followed by the minimal physical context prompt $c_i$ and a standardized answer cue requesting a single option letter (\texttt{A}, \texttt{B}, \texttt{C}, \texttt{D}, or \texttt{E}). To avoid leaking kinematic cues, $c_i$ supplies only non-visual material identities and visually ambiguous yet physically decisive parameters (\eg, densities in \textit{Liquid Interaction} and masses in \textit{Two-Body Collision}). Table~\ref{tab:suppl_prompts} provides representative prompts $c_i$ for all ten scenarios.

\par\addvspace{8pt}
\noindent\begin{minipage}{\linewidth}
\captionsetup{type=table,skip=5pt}
\centering
\caption{\textbf{Representative minimal physical context prompts $c_i$ across all ten CounterPhys scenarios.} Quantitative parameters are included only when visually ambiguous yet physically decisive (\eg, object/fluid densities in \textit{Liquid Interaction} and relative masses in \textit{Two-Body Collision}).}
\label{tab:suppl_prompts}
\footnotesize
\renewcommand{\arraystretch}{1.15}
\begin{tabularx}{\textwidth}{@{} l X @{}}
\toprule
\textbf{Scenario} & \textbf{Representative Minimal Context Prompt ($c_i$)} \\
\midrule
Cart Ride & \textit{Watch the following video, which of the five clips (A--E) shows the physically consistent motion?} \\
Liquid Interaction & \textit{A polished iron ball of density 7870 kg/m$^3$ drops into water of density 998 kg/m$^3$. Which of the five clips (A--E) shows the physically consistent motion?} \\
Inclined Plane & \textit{A soccer ball rolls down a wooden ramp toward a wooden crate with a brick-paver floor, partially obscured by a thin wooden panel. Which of the five clips (A--E) shows the physically consistent motion?} \\
Magnetic Interaction & \textit{A polished iron ball of mass 1.8 kg rolls across a ceramic tile floor. Which of the five clips (A--E) shows the physically consistent motion?} \\
Mirror Reflection & \textit{A leather ball rolls toward a wooden crate and a mirror on a wood floor. Which of the five clips (A--E) shows the physically consistent motion?} \\
Newton's Cradle & \textit{Clay balls hang from inelastic strings. Which of the five clips (A--E) shows the physically consistent motion?} \\
Pendulum & \textit{A rubber ball swings into a wooden block. Which of the five clips (A--E) shows the physically consistent motion?} \\
Planar Wall Collision & \textit{A rubber ball slides toward a brick wall with a foam-mat floor, partially obscured by a thin wooden panel. Which of the five clips (A--E) shows the physically consistent motion?} \\
Projectile Motion & \textit{A rubber ball is launched toward a brick block with a gym wood floor, partially obscured by a thin wooden panel. Which of the five clips (A--E) shows the physically consistent motion?} \\
Two-Body Collision & \textit{A soccer ball of mass 0.12 kg and a clay ball of mass 0.98 kg move across a linoleum floor. Which of the five clips (A--E) shows the physically consistent motion?} \\
\bottomrule
\end{tabularx}
\end{minipage}
\par\addvspace{8pt}

\subsection{Answer Parsing and Scoring}
\label{app:answer_parsing}

All reported scores are computed deterministically from the model's returned answer text only; separately stored reasoning traces are excluded from answer extraction. Because some models state their selected option first and then list per-option justifications (\eg, \texttt{D} followed by bullet explanations of \texttt{A}--\texttt{E}), whereas others reason first and conclude with an explicit answer statement (\eg, Answer: E, the correct answer is A, or a concluding standalone letter), the parser follows a fixed priority order: (i) an exact single-letter response or leading standalone option marker at the beginning of the answer text (preventing subsequent distractor discussions from overwriting the chosen option), (ii) an explicit final answer cue (\eg, Answer: X or correct answer is X), and (iii) a concluding standalone option letter in $\{\texttt{A},\texttt{B},\texttt{C},\texttt{D},\texttt{E}\}$. Any empty output (\eg, an upstream error with empty answer text despite non-empty reasoning) or response that fails to yield an unambiguous choice in $\{\texttt{A},\texttt{B},\texttt{C},\texttt{D},\texttt{E}\}$ is marked invalid and scored as incorrect in overall accuracy over all $1{,}000$ instances. Mechanism-level vulnerability is quantified by the distractor selection rate $R_{m,d}$ defined in Eq.~(3) of the main paper: the fraction of all candidate distractors mapped to primary mechanism $d$ that model $m$ erroneously selects.

\subsection{Models}
\label{app:model_descriptions}

We evaluate 22 multimodal large language models (MLLMs), including 8 proprietary models and 14 open-weight models. The open-weight models are further divided into 6 general-purpose models and 8 specialized models, covering a range of model architectures, parameter scales, and multimodal learning objectives. This selection allows us to examine physical reasoning across both general-purpose multimodal systems and models specifically developed for visual understanding, embodied intelligence, or physical-world reasoning.

\textbf{Proprietary models.}

We evaluate eight proprietary models from OpenAI, Anthropic, Meta, and Google DeepMind. These models are accessed through their respective hosted interfaces or APIs.

\begin{itemize}

\item \textbf{GPT-6-Astra.}
GPT-6 Astra is OpenAI's reasoning-oriented model for demanding professional and technical tasks. Its documented capabilities include complex reasoning, software engineering, scientific analysis, and computer use, combining language-based reasoning with multimodal input processing.

\item \textbf{GPT-6.1-Sol.}
GPT-6.1 Sol is an updated model in the GPT-6 Sol series. OpenAI describes it as targeting complex coding, agentic workflows, and professional tasks, with improvements over the preceding GPT-6 Sol model.

\item \textbf{GPT-6-Sol.}
GPT-6 Sol is a reasoning model designed for complex coding and agentic workflows. It provides a general-purpose alternative within the GPT-6 family, with an emphasis on multi-step task execution.

\item \textbf{Claude-Fable-5.2.}
Claude Fable 5.2 is an Anthropic model positioned for demanding reasoning and long-horizon agentic tasks. It supports image and text inputs, with adaptive reasoning and multimodal capabilities documented in its official model materials.

\item \textbf{Claude-Sonnet-5.5.}
Claude Sonnet 5.5 is a general-purpose model designed to balance inference efficiency and capability. Its documented applications include coding, data analysis, visual understanding, and agentic tool use.

\item \textbf{Claude-Opus-5.5.}
Claude Opus 5.5 is a high-capability model in the Claude family, targeting complex knowledge work and extended agentic workflows. It supports multimodal inputs and adaptive reasoning.

\item \textbf{Muse-Wonder.}
Muse Wonder is Meta's model for complex software engineering and long-running agentic tasks. Its documented input modalities include text, images, video, audio, and PDF documents, and it supports multi-step planning, tool use, and delegated sub-agent workflows.

\item \textbf{Gemini-4-Argon.}
Gemini 4 Argon is a natively multimodal reasoning model developed by Google DeepMind. It accepts text, image, audio, and video inputs, and is designed for complex tasks involving multimodal understanding, long-context reasoning, and technical problem solving.

\end{itemize}

\textbf{General-purpose open-weight models.}

This group contains six open-weight models designed for broad language and multimodal applications. They differ in model scale and architecture, while several provide native image and video understanding.

\begin{itemize}

\item \textbf{Ling-3.2-Flash.}
Ling-3.2-Flash is a native multimodal model developed by Ant Group. It supports image, text, and video inputs, with documented capabilities in complex visual understanding, long-horizon agent tasks, and spatial and 3D reasoning.

\item \textbf{Hy4.}
Hy4 is a large-scale Mixture-of-Experts (MoE) model developed by Tencent's Hunyuan team. Its language backbone contains 770B parameters, with approximately 49B activated per token. It integrates a vision encoder for processing images and video frames alongside text.

\item \textbf{Kimi-K3.1-Pro.}
Kimi K3.1 Pro is an open-weight multimodal model developed by Moonshot AI, based on the Kimi K3 model with substantially expanded post-training. It supports text, image, and video inputs, and is designed for complex reasoning, coding, and agentic workflows.

\item \textbf{DeepSeek-V4.1-Flash.}
DeepSeek V4.1 Flash is a multimodal MoE model with a Causal Encoder--Decoder architecture. It contains 552B total parameters, with asymmetric activation of 8B parameters for input processing and 16B for output generation. The model provides native visual understanding alongside general-purpose reasoning capabilities.

\item \textbf{Qwen3.8-Max.}
Qwen3.8-Max is a large-scale multimodal MoE model in the Qwen3.8 family, with 2.4T parameters and support for image, text, and video inputs. Its documented capabilities include visual understanding, long-context document and video processing, and multi-step planning.

\item \textbf{Qwen3.8-27B.}
Qwen3.8-27B is the dense 27B-parameter model in the Qwen3.8 family. It adopts a hybrid-attention architecture combining Gated DeltaNet and full-attention layers, and supports multimodal processing through its vision components.

\end{itemize}

\textbf{Specialized open-weight models.}

The remaining eight open-weight models are developed with more specific emphasis on visual-language understanding, embodied intelligence, or physical-world reasoning. Their inclusion allows us to assess whether specialization in these domains translates into improved performance on controlled physical-interaction tasks.

\begin{itemize}

\item \textbf{Qwen3-VL-4B.}
Qwen3-VL-4B is the 4B-scale variant of Qwen's vision-language model family. The Qwen3-VL architecture combines dynamic-resolution visual encoding with multi-level visual feature integration and spatial-temporal positional encoding, supporting image and video understanding.

\item \textbf{Qwen3-VL-8B.}
Qwen3-VL-8B is the 8B-scale variant of the same vision-language architecture. It retains the family's visual encoding and spatial-temporal modeling components for processing image and video inputs.

\item \textbf{Qwen3-VL-32B.}
Qwen3-VL-32B is the largest evaluated variant in this group. It uses the Qwen3-VL architecture, which integrates visual features into the language model and encodes spatial and temporal information to support fine-grained visual and video understanding.

\item \textbf{RynnBrain1.1-9B.}
RynnBrain 1.1-9B is an embodied foundation model developed by Alibaba DAMO Academy. Built on a unified vision-language architecture, it targets egocentric scene understanding, spatial reasoning, 3D grounding, and action-relevant interaction understanding.

\item \textbf{HY-Embodied-VLM-1.0.}
HY-Embodied-VLM-1.0 is an efficient MoE vision-language model developed by Tencent Robotics X, the Hy Vision Team, and Futian Laboratory. It contains approximately 30B total parameters, activating around 3B parameters per token, and is designed for multimodal perception and reasoning in physical-world embodied-agent settings.

\item \textbf{Cosmos-Reason2-32B.}
Cosmos-Reason2-32B is an open 32B-parameter vision-language reasoning model developed by NVIDIA for physical AI and embodied reasoning. It is designed to interpret spatial and temporal information in visual observations and reason about physical interactions using learned physical knowledge and common sense.

\item \textbf{Cosmos3-Nano.}
Cosmos3-Nano is a 16B-parameter omnimodal world foundation model developed by NVIDIA. It is designed to support world understanding, simulation, prediction, and action reasoning within a unified multimodal framework.

\item \textbf{Cosmos3-Super.}
Cosmos3-Super is the 64B-parameter model in the Cosmos 3 family. It shares the family's unified multimodal architecture and targets higher-capability world modeling, including multimodal understanding and the generation of physical-world data.

\end{itemize}

\endgroup

\clearpage
\begingroup
\section{Additional Experimental Results}
\label{app:supp_results}
\raggedbottom
\clubpenalty=10000
\widowpenalty=10000

\subsection{Complete 22-Model Mechanism Breakdown}
\label{app:full_mechanism}

Table~\ref{tab:suppl_full_mech} and Fig.~\ref{fig:suppl_mech_heatmap} extend Table~3 of the main paper to all 22 evaluated models. In Fig.~\ref{fig:suppl_mech_heatmap}, models with higher overall accuracy generally have lower distractor selection rates for translational and geometric mechanisms (\texttt{INER}, \texttt{MOM}, \texttt{CONT}, \texttt{TEMP}, \texttt{KIN}, \texttt{MIRR}). For \textit{Rotational Dynamics} (\texttt{ROT}, dashed highlight), the selection rate rises from $\sim\!20\%$ in weaker models to $32.1\%$--$33.2\%$ in GPT-6 Astra and GPT-6.1 Sol. Selection rates for \textit{Buoyancy--Density Response} (\texttt{BUOY}) and \textit{Fluid Dynamics} (\texttt{FLUID}) remain high across both proprietary and open-weight models.

\par\addvspace{8pt}
\noindent\begin{minipage}{\linewidth}
\captionsetup{type=table,skip=5pt}
\centering
\definecolor{swjointband}{RGB}{238,238,238}
\caption{\textbf{Complete distractor selection rate (\%) $\downarrow$ across all 13 physical mechanisms for all 22 models.} Lower values indicate stronger resistance to physical hallucinations. This table complements Table~3 of the main paper by reporting the full set of proprietary and open-weight models.}
\label{tab:suppl_full_mech}
\footnotesize
\setlength{\tabcolsep}{3.0pt}
\renewcommand{\arraystretch}{1.08}
\begin{tabular*}{\textwidth}{@{\extracolsep{\fill}} l *{6}{c} @{\hspace{7pt}} *{7}{c} @{}}
\toprule
& \multicolumn{6}{c}{\textbf{Intuitive Physical Causality}} & \multicolumn{7}{c}{\textbf{Physical Process Consistency}} \\
\cmidrule(lr){2-7} \cmidrule(lr){8-14}
\textbf{Model} & INER & MOM & COLL & CONT & BUOY & MAG & TEMP & TRAJ & KIN & ROT & OSC & FLUID & MIRR \\
\midrule
\rowcolor{swjointband}
\multicolumn{14}{l}{\textit{Proprietary Models}} \\
GPT-6.1 Sol~\cite{openai2026gpt61} & 3.0 & 0.9 & 9.9 & 7.3 & 27.3 & 11.5 & 5.9 & 10.4 & 6.3 & 33.2 & 14.3 & 12.6 & 2.5 \\
GPT-6 Astra~\cite{openai2026gpt6} & 4.3 & 0.9 & 9.8 & 1.8 & 21.2 & 9.2 & 4.0 & 6.1 & 3.5 & 32.1 & 11.1 & 20.4 & 2.1 \\
GPT-6 Sol~\cite{openai2026gpt6sol} & 6.1 & 12.1 & 14.7 & 14.7 & 27.3 & 11.0 & 13.5 & 17.4 & 15.0 & 23.5 & 32.8 & 20.4 & 8.8 \\
Claude Fable 5.2~\cite{anthropic2026fable52} & 6.7 & 0.0 & 12.2 & 5.5 & 27.3 & 19.2 & 3.5 & 10.4 & 5.3 & 21.9 & 20.1 & 14.6 & 6.2 \\
Claude Sonnet 5.5~\cite{anthropic2026sonnet55} & 10.4 & 5.6 & 20.0 & 22.9 & 39.4 & 23.0 & 14.6 & 18.3 & 15.4 & 24.1 & 28.3 & 9.7 & 13.3 \\
Claude Opus 5.5~\cite{anthropic2026claude55} & 7.9 & 11.2 & 16.6 & 12.8 & 45.5 & 20.5 & 10.8 & 13.0 & 14.7 & 22.5 & 33.6 & 9.7 & 11.2 \\
Muse Wonder~\cite{meta2026musewonder} & 9.8 & 22.4 & 21.1 & 11.0 & 15.2 & 19.8 & 16.7 & 19.1 & 18.7 & 18.2 & 38.5 & 17.5 & 11.2 \\
Gemini 4 Argon~\cite{google2026gemini4argon} & 8.5 & 27.1 & 16.7 & 10.1 & 30.3 & 18.5 & 9.3 & 23.5 & 20.7 & 16.6 & 30.3 & 23.3 & 18.8 \\
\midrule
\rowcolor{swjointband}
\multicolumn{14}{l}{\textit{Open-Weight Models}} \\
Ling 3.2 Flash~\cite{inclusionai2026ling32} & 15.2 & 16.8 & 19.9 & 29.4 & 33.3 & 18.2 & 18.2 & 30.4 & 20.2 & 22.5 & 22.1 & 20.4 & 19.6 \\
Hy4~\cite{tencent2026hy4} & 16.5 & 3.7 & 16.7 & 31.2 & 24.2 & 18.8 & 15.7 & 19.1 & 18.3 & 15.5 & 20.9 & 14.6 & 20.8 \\
Kimi K3.1 Pro~\cite{moonshot2026kimik31} & 16.5 & 27.1 & 17.8 & 16.5 & 33.3 & 21.8 & 13.8 & 19.1 & 14.6 & 15.5 & 23.0 & 20.4 & 15.4 \\
DeepSeek V4.1 Flash~\cite{xu2026deepseekv41} & 16.5 & 14.0 & 20.2 & 22.9 & 39.4 & 17.8 & 17.2 & 20.9 & 21.2 & 21.9 & 21.7 & 22.3 & 22.1 \\
Qwen3.8 Max~\cite{qwen2026qwen38} & 3.0 & 17.8 & 19.5 & 23.9 & 18.2 & 15.0 & 14.0 & 14.8 & 19.0 & 16.0 & 32.8 & 10.7 & 12.9 \\
Qwen3.8 27B~\cite{qwen2026qwen3827b} & 18.3 & 18.7 & 20.6 & 33.0 & 33.3 & 18.8 & 17.5 & 19.1 & 18.2 & 22.5 & 21.3 & 10.7 & 20.8 \\
Qwen3-VL 4B~\cite{bai2025qwen3vl} & 16.5 & 25.2 & 23.6 & 27.5 & 39.4 & 21.8 & 17.7 & 24.3 & 25.8 & 20.3 & 15.6 & 12.6 & 25.0 \\
Qwen3-VL 8B~\cite{bai2025qwen3vl} & 21.3 & 13.1 & 22.0 & 33.9 & 30.3 & 18.0 & 16.0 & 23.5 & 21.9 & 19.8 & 20.9 & 15.5 & 20.8 \\
Qwen3-VL 32B~\cite{bai2025qwen3vl} & 18.9 & 27.1 & 20.3 & 23.9 & 21.2 & 20.5 & 16.8 & 28.7 & 25.1 & 19.3 & 18.9 & 22.3 & 26.2 \\
RynnBrain1.1 9B~\cite{li2026rynnbrain11} & 20.7 & 21.5 & 19.8 & 20.2 & 18.2 & 19.2 & 18.4 & 30.4 & 19.2 & 21.9 & 20.1 & 17.5 & 22.5 \\
HY-Embodied-VLM-1.0~\cite{wang2026hyembodied} & 20.1 & 21.5 & 20.1 & 24.8 & 27.3 & 18.2 & 18.9 & 19.1 & 19.4 & 25.1 & 20.9 & 14.6 & 20.8 \\
Cosmos-Reason2 32B~\cite{nvidia2025cosmosreason2} & 20.1 & 26.2 & 20.3 & 26.6 & 39.4 & 19.2 & 16.8 & 18.3 & 21.8 & 20.9 & 19.7 & 21.4 & 25.0 \\
Cosmos3 Nano~\cite{nvidia2026cosmos3} & 23.2 & 12.1 & 18.8 & 42.2 & 24.2 & 17.8 & 18.5 & 18.3 & 15.5 & 17.1 & 25.0 & 23.3 & 19.6 \\
Cosmos3 Super~\cite{nvidia2026cosmos3} & 16.5 & 20.6 & 18.7 & 22.9 & 27.3 & 15.5 & 16.7 & 16.5 & 21.9 & 19.8 & 19.7 & 20.4 & 22.5 \\
\bottomrule
\end{tabular*}
\end{minipage}
\par\addvspace{10pt}

\begin{center}
\begin{minipage}{\linewidth}
\captionsetup{type=figure}
    \centering
    \includegraphics[width=0.98\textwidth]{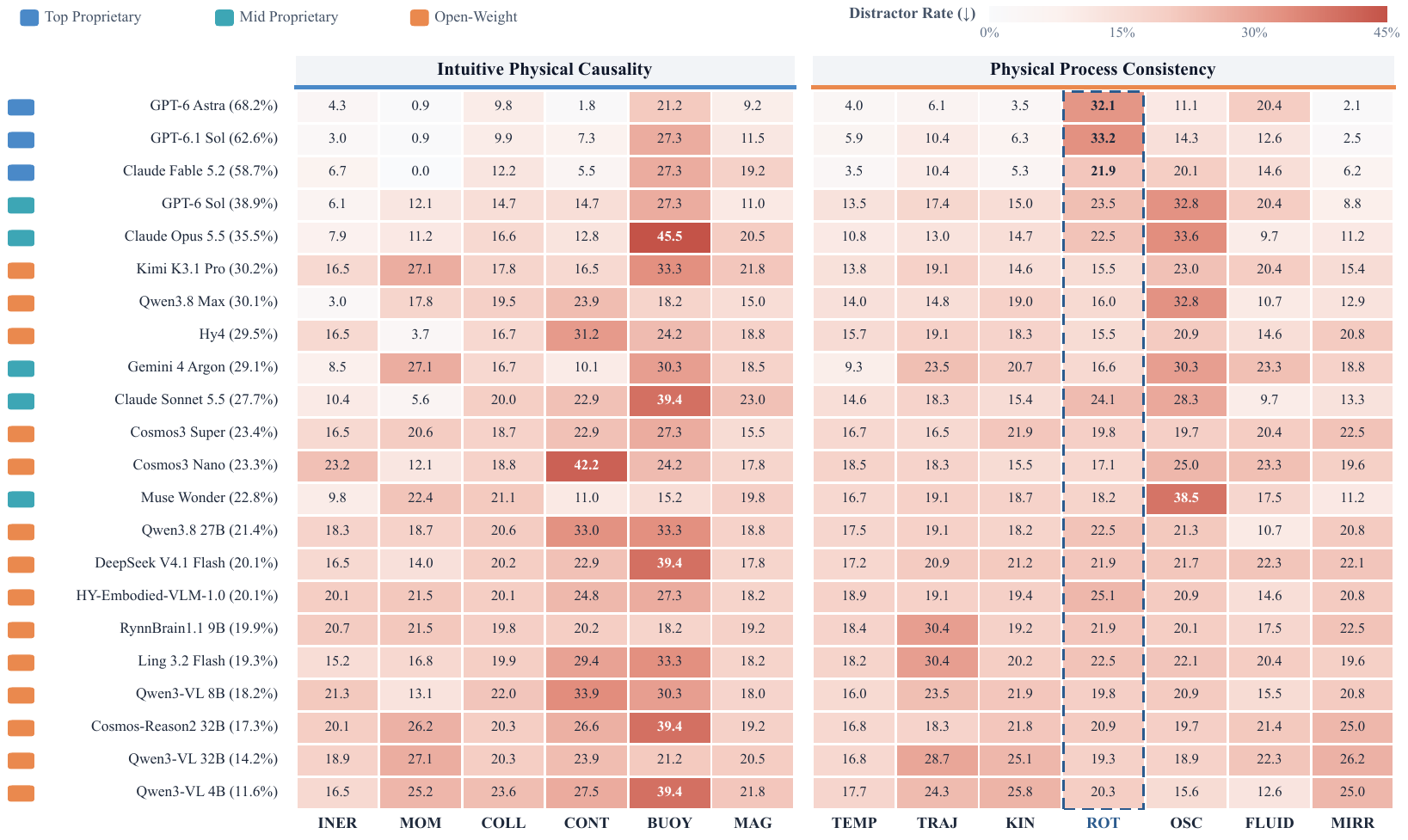}
    \caption{\textbf{Distractor selection rate heatmap across all 22 models and 13 physical mechanisms.} Models are ordered by overall accuracy (top to bottom). While top reasoning models suppress first-order translational and geometric errors (\texttt{INER}, \texttt{MOM}, \texttt{CONT}, \texttt{TEMP}, \texttt{KIN}, \texttt{MIRR}), \textit{Rotational Dynamics} (\texttt{ROT}, dashed box) intensifies at the top of the leaderboard alongside persistent errors in \texttt{BUOY} and \texttt{FLUID}.}
    \label{fig:suppl_mech_heatmap}
\end{minipage}
\end{center}

\clearpage
\subsection{Option-Position Bias Analysis}
\label{app:position_bias}

Because CounterPhys distributes ground-truth labels uniformly across options \texttt{A}--\texttt{E} ($\approx 20\%$ each), systematic position bias provides an informative diagnostic for why several open-weight and embodied models stall near or below the $20\%$ chance baseline. Fig.~\ref{fig:suppl_pos_bias} shows the predicted option distribution for all 22 models alongside their maximum absolute deviation from uniform $20\%$. HY-Embodied-VLM-1.0 ($97.1\%$ Option \texttt{A}), RynnBrain1.1 9B ($86.3\%$ \texttt{A}), and Qwen3.8 27B ($77.1\%$ \texttt{A}) show a strong preference for the first option when the five clips share the same opening segment, and Cosmos3 Nano ($52.3\%$ \texttt{C}) and Cosmos3 Super ($50.8\%$ \texttt{A}) exhibit $>30\,\text{pp}$ positional skew. By contrast, frontier reasoning models maintain much more balanced distributions (\eg, Claude Fable 5.2 within $3.6\,\text{pp}$ of uniform, GPT-6 Astra within $8.7\,\text{pp}$), supporting the interpretation that their gains are less affected by systematic positional preferences.

\begin{center}
\begin{minipage}{\linewidth}
\captionsetup{type=figure}
    \centering
    \includegraphics[width=0.95\textwidth]{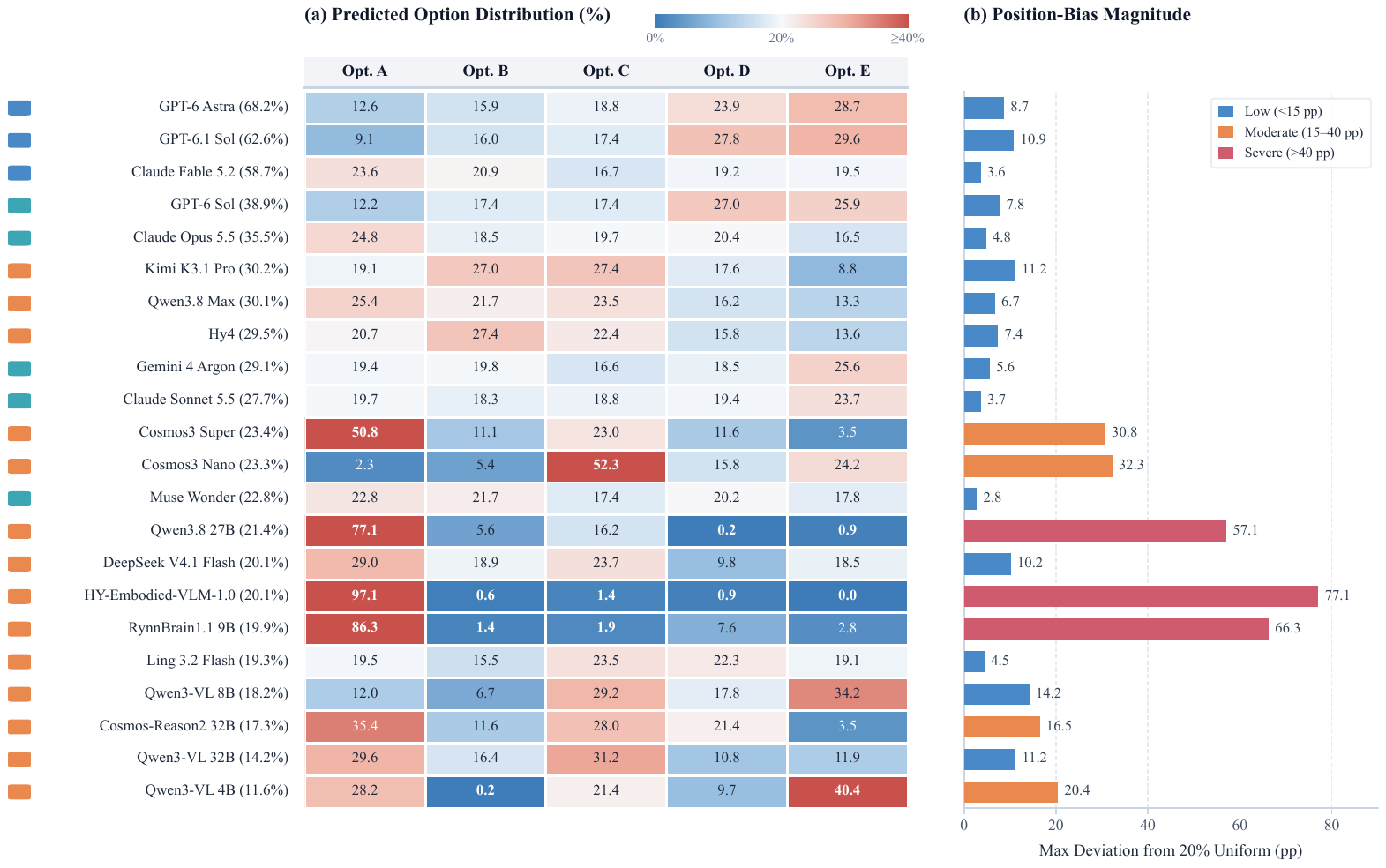}
    \caption{\textbf{Option-position bias across all 22 models.} \emph{Left}: percentage of predictions assigned to each option letter (\texttt{A}--\texttt{E}), compared against the uniform $20\%$ ground-truth prior. \emph{Right}: maximum absolute deviation from $20\%$ (percentage points). Several near-chance open-weight and embodied models collapse strongly onto a single option letter (\eg, Option \texttt{A} or \texttt{C}) when faced with five shared-prefix clips.}
    \label{fig:suppl_pos_bias}
\end{minipage}
\end{center}

\subsection{Hardest Counterfactual Perturbation Subtypes}
\label{app:hardest_subtypes}

Fig.~\ref{fig:suppl_hardest} ranks the 15 counterfactual perturbation subtypes (among all subtypes with $N \ge 15$) with the highest average selection rate across the top three frontier models (GPT-6 Astra, GPT-6.1 Sol, and Claude Fable 5.2). Four of the nine most frequently selected subtypes are localized \textit{backspin bursts} (\textit{Pendulum} $44.4\%$, \textit{Projectile} $41.7\%$, \textit{Planar Wall} $28.6\%$, and \textit{Inclined Plane} $27.0\%$), followed by delayed fluid drag ($36.2\%$), exaggerated projectile rebound ($32.7\%$), and magnetic field omission ($32.6\%$ mean, driven by $73.9\%$ selection in Claude Fable 5.2 vs.\ $10.9\%$--$13.0\%$ in GPT-6 variants).

\begin{center}
\begin{minipage}{\linewidth}
\captionsetup{type=figure}
    \centering
    \includegraphics[width=0.92\textwidth]{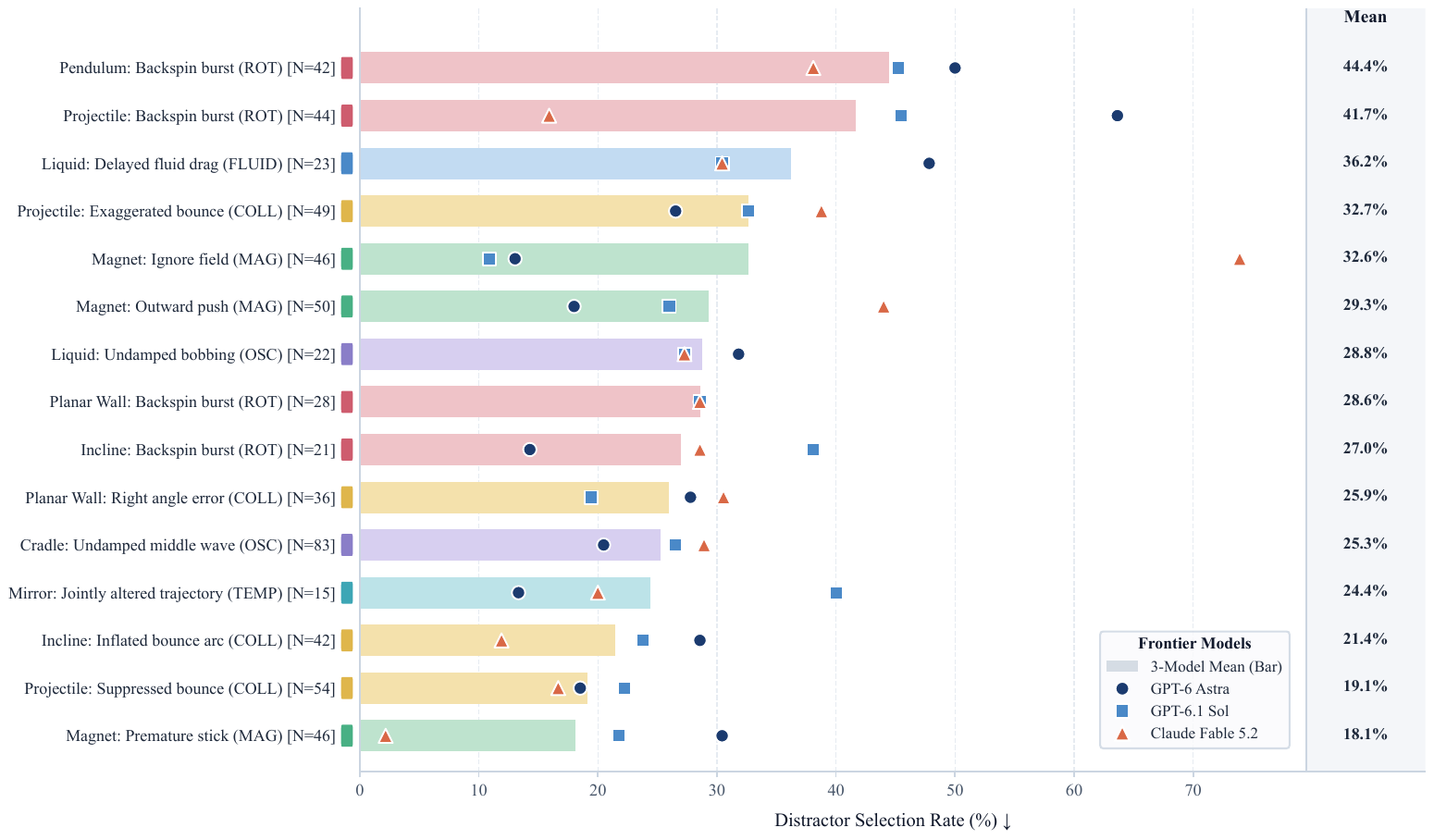}
    \caption{\textbf{Top-15 hardest counterfactual perturbation subtypes for frontier reasoning models.} Bars and the right-hand \textit{Mean} column show the mean distractor selection rate across GPT-6 Astra, GPT-6.1 Sol, and Claude Fable 5.2 (over all subtypes with $N \ge 15$); markers show individual model rates. Color encodes the primary physical mechanism (red: \texttt{ROT}; blue: \texttt{FLUID}; green: \texttt{MAG}; purple: \texttt{OSC}; amber: \texttt{COLL}; teal: \texttt{TEMP}).}
    \label{fig:suppl_hardest}
\end{minipage}
\end{center}

\clearpage
\subsection{Inter-Model Agreement and Complementarity}
\label{app:model_agreement}

Fig.~\ref{fig:suppl_agreement} examines whether clearly above-chance models fail on the same instances or exhibit complementary blind spots, restricting the analysis to the Top-8 models to avoid inflating Oracle coverage via near-chance guessing. Within the same model family, GPT-6 Astra and GPT-6.1 Sol agree on $75.0\%$ of instances; across families, agreement between GPT-6 Astra and Claude Fable 5.2 drops to $57.0\%$ (and $54.1\%$ for GPT-6.1 Sol vs.\ Claude Fable 5.2). Consequently, combining just the top three models raises Oracle accuracy from $68.2\%$ to $84.1\%$ ($+15.9\,\text{pp}$), reflecting strong cross-family complementarity (\eg, GPT-6's advantage on magnetic fields vs.\ Claude's lower error rate on projectile backspin). Yet the Top-3 Oracle still trails the $90.6\%$ human baseline by $6.5\,\text{pp}$, and even combining all Top-8 models reaches $93.5\%$ Oracle accuracy ($65$ instances remain unsolved across all eight models).

\begin{center}
\begin{minipage}{\linewidth}
\captionsetup{type=figure}
    \centering
    \includegraphics[width=0.96\textwidth]{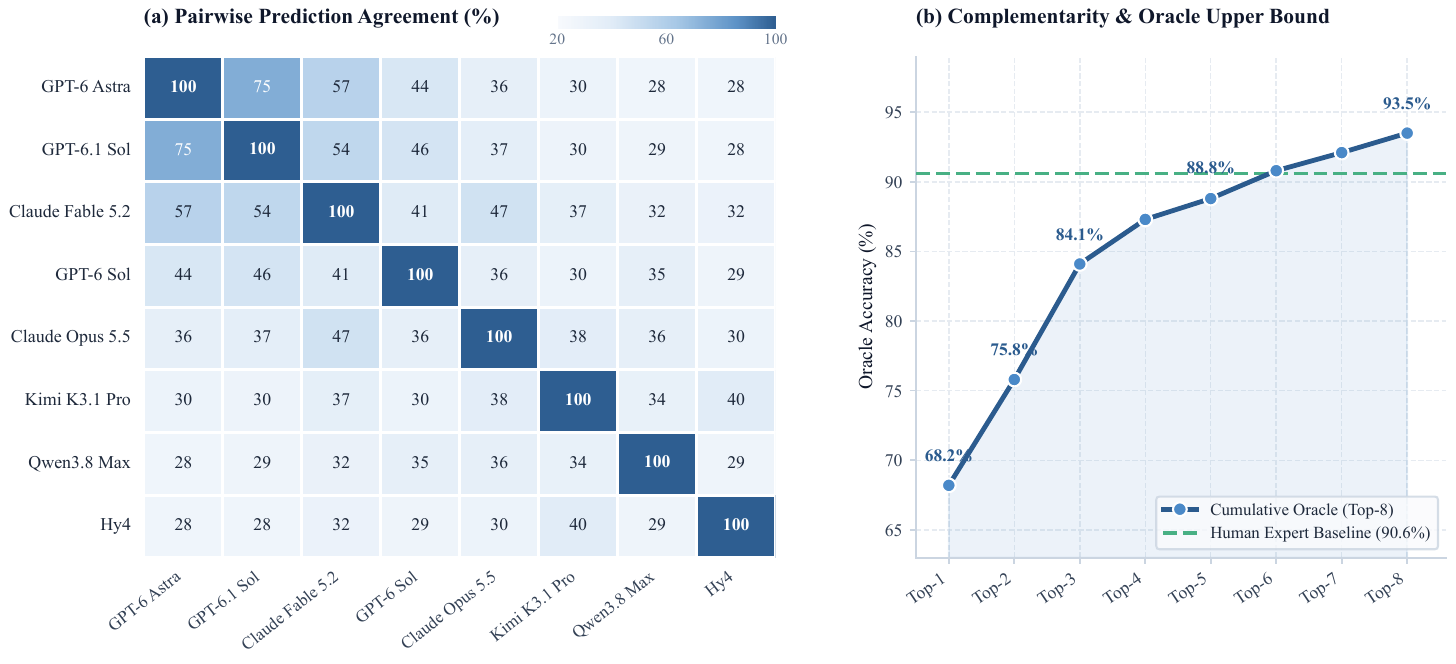}
    \caption{\textbf{Inter-model prediction agreement and Oracle complementarity across the Top-8 models.} \textbf{(a)} Pairwise prediction agreement (\%) across the Top-8 above-chance models (excluding near-chance models). \textbf{(b)} Cumulative Oracle accuracy from Top-1 to Top-8 in descending accuracy order, compared against the $90.6\%$ human baseline.}
    \label{fig:suppl_agreement}
\end{minipage}
\end{center}

\subsection{Reasoning Depth: Correct vs.\ Incorrect Predictions}
\label{app:reasoning_depth}

Fig.~\ref{fig:suppl_reasoning} compares median completion-token usage and per-instance latency between correct and incorrect predictions for six reasoning-enabled proprietary models. For the two strongest models, incorrect predictions consume substantially \emph{more} tokens and time than correct ones: GPT-6 Astra uses $1.67\times$ as many median tokens on errors ($259$ vs.\ $155$; latency $17.1\,\text{s}$ vs.\ $14.3\,\text{s}$) and GPT-6.1 Sol uses $1.40\times$ ($319$ vs.\ $228$; latency $17.5\,\text{s}$ vs.\ $14.9\,\text{s}$). This quantitatively corroborates Section~5 of the main paper: frontier failures are not caused by insufficient reasoning budget, but rather by extended post-hoc rationalization when visual grounding of subtle physical constraints fails.

\begin{center}
\begin{minipage}{\linewidth}
\captionsetup{type=figure}
    \centering
    \includegraphics[width=0.95\textwidth]{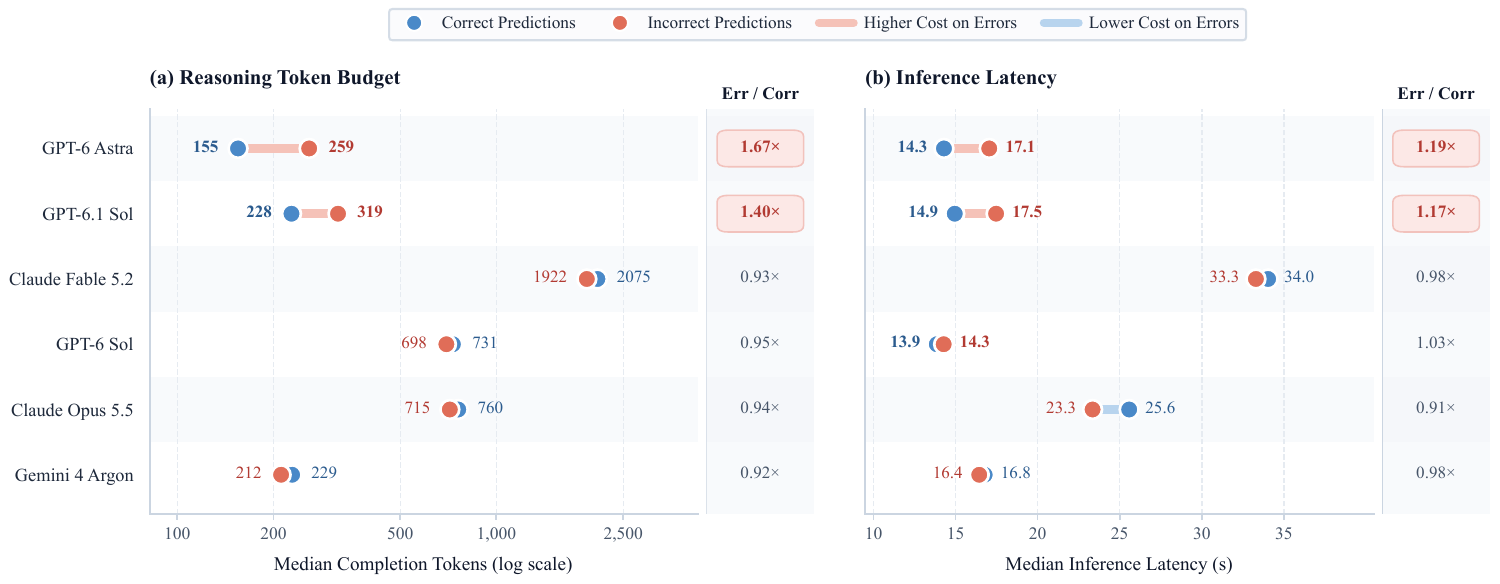}
    \caption{\textbf{Reasoning token budget and inference latency on correct vs.\ incorrect predictions.} Across the strongest reasoning models (GPT-6 Astra and GPT-6.1 Sol), incorrect predictions consume $1.40\times$--$1.67\times$ more completion tokens and longer latency than correct predictions, reflecting post-hoc rationalization rather than insufficient compute.}
    \label{fig:suppl_reasoning}
\end{minipage}
\end{center}

\clearpage
\subsection{Error-Class Flow Analysis}
\label{app:error_flow}

Complementing the mechanism breakdown, Fig.~\ref{fig:error-flow} traces how errors made by four representative models flow from the ten scenarios through four mutually exclusive broad error classes. Whereas the underlying distractor pool is split across \textit{Physical Outcome} ($30\%$), \textit{Motion Dynamics} ($44\%$), \textit{Temporal Evolution} ($15\%$), and \textit{Spatial / Visual Consistency} ($11\%$), the top three reasoning models make relatively few errors classified as spatial/visual consistency (2\%–3\% of their errors) and temporal evolution (7\%–10\%), with 87\%–91\% of their errors concentrated in Physical Outcome and Motion Dynamics. By contrast, Gemini 4 Argon ($70.9\%$ error rate) distributes its mistakes closely in proportion to the underlying pool ($34\%$, $42\%$, $13\%$, and $11\%$).

\begin{center}
\begin{minipage}{\linewidth}
\captionsetup{type=figure}
    \centering
    \includegraphics[width=0.82\textwidth]{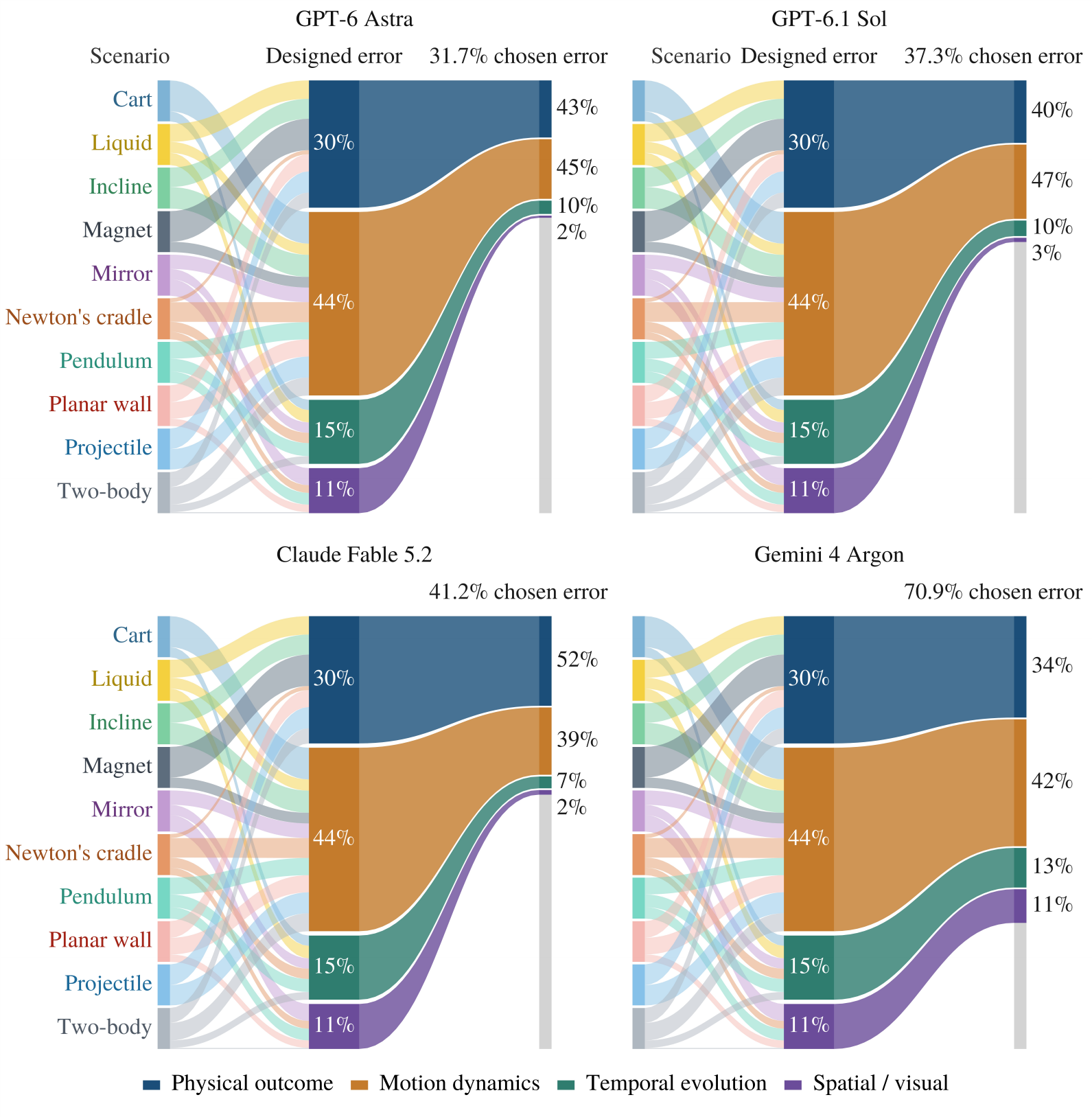}
    \caption{\textbf{Designed error classes by scenario and the share of errors selected by four representative models.}
    Each panel visualizes one model.
    The left and middle bands map distractors from the ten scenarios to four mutually exclusive classes, namely physical outcome ($30\%$), motion dynamics ($44\%$), temporal evolution ($15\%$), and spatial or visual consistency ($11\%$).
    The right band represents each model's selected wrong answers; its height reflects the model's error rate over valid responses (GPT-6 Astra $31.7\%$, GPT-6.1 Sol $37.3\%$, Claude Fable 5.2 $41.2\%$, Gemini 4 Argon $70.9\%$), and the adjacent percentages denote the share of each model's wrong answers falling into each class.}
    \label{fig:error-flow}
\end{minipage}
\end{center}

\endgroup

\clearpage
\begingroup
\section{Ten-Scenario Dataset Examples and Human Rationales}
\label{app:dataset_examples}
\raggedbottom
\clubpenalty=10000
\widowpenalty=10000

\paragraph{Human Evaluation as Evidence of Benchmark Validity.}
The human evaluation provides an important validation of CounterPhys beyond aggregate task accuracy. On a stratified sample of 160 instances, human participants achieved an accuracy of 90.6\% while receiving the same minimal scene descriptions and candidate videos as the evaluated models. This high performance indicates that the physical inconsistencies introduced by our counterfactual interventions are, in most cases, perceptually identifiable and distinguishable by human observers without access to the underlying simulation parameters or additional physical information.

Participants selected the physically consistent video and explained in writing why they rejected each alternative. In their explanations, participants identified when an event became implausible, described the inconsistency in the observed motion, and related it to the relevant physical constraint. The examples in Fig.~\ref{fig:human-evaluation} include explanations of collision outcomes, rotational compatibility, oscillation behavior, fluid resistance, and spatiotemporal continuity. These accounts show how participants used observable physical cues to rule out counterfactuals.

The controlled evaluation protocol further strengthens this evidence. Human participants and models were presented with the same five candidate videos and the same minimal task descriptions, without being provided with complete initial conditions or hidden simulation parameters. Consequently, the human results establish that the benchmark instances are generally solvable under the information available to the evaluated models, rather than requiring privileged access to simulator states. The difference in accuracy between human participants (90.6\%) and the models suggests that models still struggle to identify and interpret physical inconsistencies in video.

The accuracy scores and written explanations suggest that participants could generally detect the violations under the study conditions and identify the physical constraints at issue. Although human judgments alone do not constitute a formal proof of the numerical validity of every simulated intervention, they provide an independent, behavior-level validation that the benchmark tests interpretable physical consistency understanding rather than relying solely on arbitrary visual differences.

Fig.~\ref{fig:participant-page} shows the interface used for human evaluation, and Fig.~\ref{fig:human-evaluation} presents one complete CounterPhys instance from each of the ten scenarios alongside key video frames, the written human rationale, and the selected vs.\ ground-truth option.

\begin{center}
\begin{minipage}{\linewidth}
\captionsetup{type=figure}
    \centering
    \includegraphics[height=0.72\textheight,keepaspectratio]{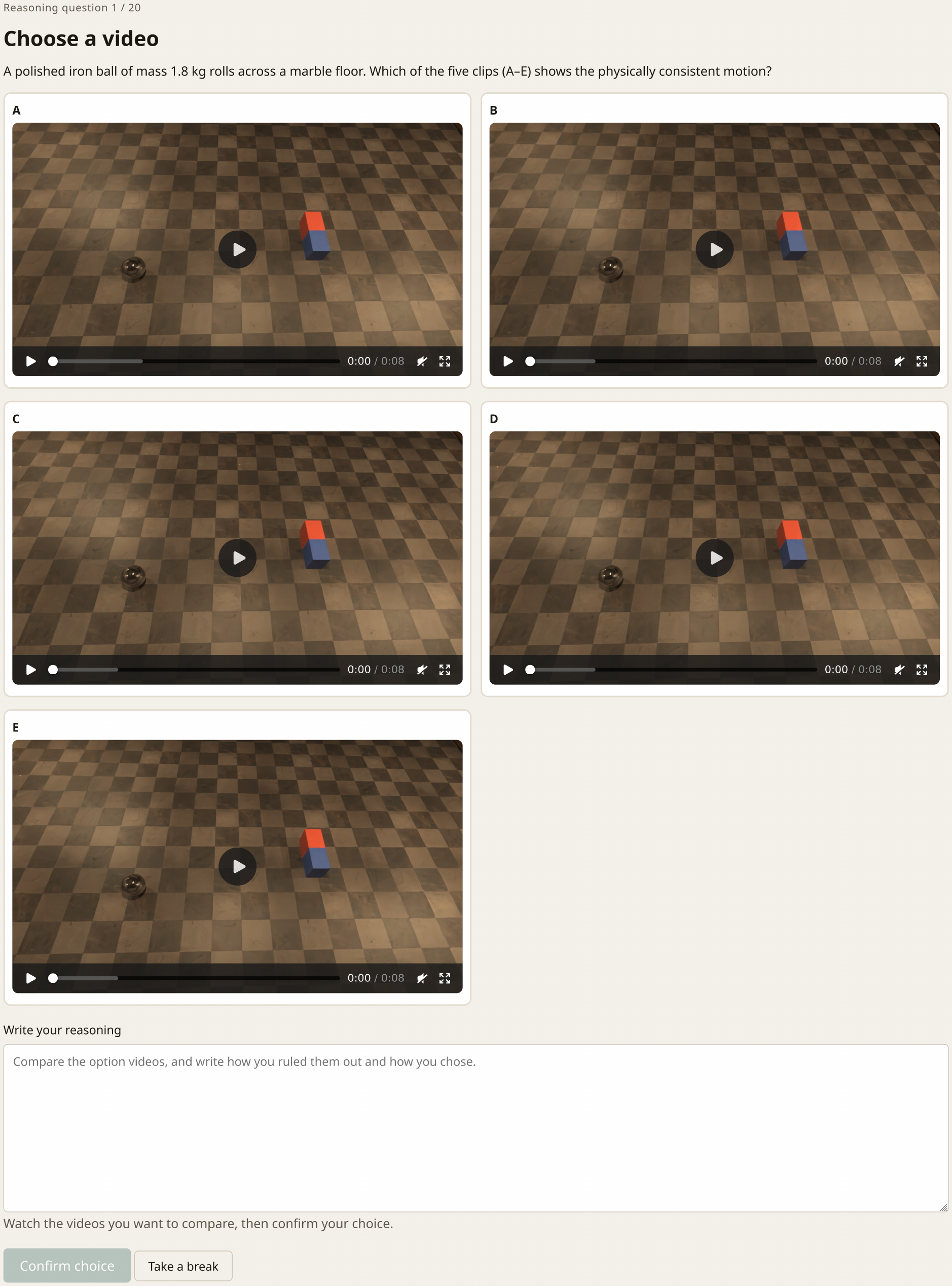}
    \caption{\textbf{Human evaluation interface exemplar.}
    Each instance presents the scene context and all five candidate videos together in randomized order. Participants may replay any clip, select the physically consistent continuation, and must write a rationale detailing how the four counterfactual options were ruled out. The interface provides a bilingual (EN/CN) setup to accommodate participants and facilitate test completion.}
    \label{fig:participant-page}
\end{minipage}
\end{center}

\clearpage
\begin{center}
\begin{minipage}{\linewidth}
\captionsetup{type=figure}
    \centering
    \includegraphics[height=0.9\textheight,width=\textwidth,keepaspectratio]{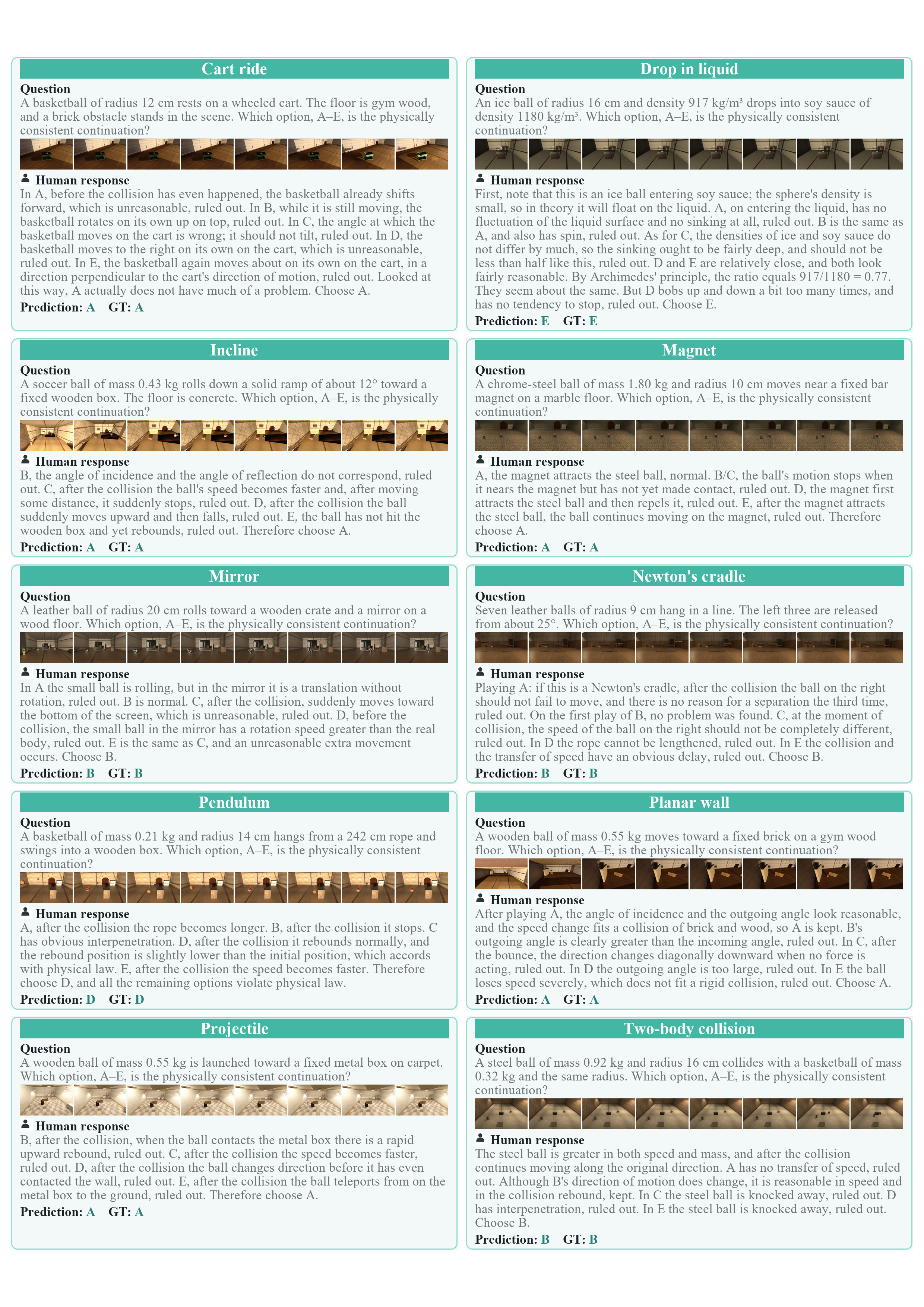}
    \caption{\textbf{Ten-scenario CounterPhys examples with human answers and written reasoning.}
    One completed example from each scenario showing the question, key video frames, written rationale, and selected option next to the ground-truth answer. These examples illustrate human judgments based on explicit physical constraints including collision outcomes, rotational compatibility, oscillation damping, fluid resistance, and spatiotemporal continuity.}
    \label{fig:human-evaluation}
\end{minipage}
\end{center}

\endgroup

\clearpage
\begingroup
\section{Additional Reasoning Case Studies}
\label{app:case_studies}
\raggedbottom
\clubpenalty=10000
\widowpenalty=10000

Figs.~\ref{fig:case_01}--\ref{fig:case_15} present $15$ qualitative reasoning case studies spanning all ten CounterPhys scenarios and featuring all $11$ evaluated models that emit explicit textual rationales, comprising $11$ failure cases (Section~\ref{app:failure_cases}) and $4$ successful discrimination cases (Section~\ref{app:correct_cases}). Following the main paper's qualitative layout, each full-width card displays the scenario prompt $c_i$, a streamlined six-frame filmstrip from the original clips, the model's reasoning excerpt with key \textbf{correct steps} highlighted in green and \textbf{erroneous steps} highlighted in red, and a diagnosis of whether the model successfully distinguished the physically consistent continuation from the counterfactual distractors.

\subsection{Failure Case Studies}
\label{app:failure_cases}

\par\addvspace{4pt}
\begin{center}
\begin{minipage}{\linewidth}
\captionsetup{type=figure}
    \centering
    \includegraphics[width=\textwidth]{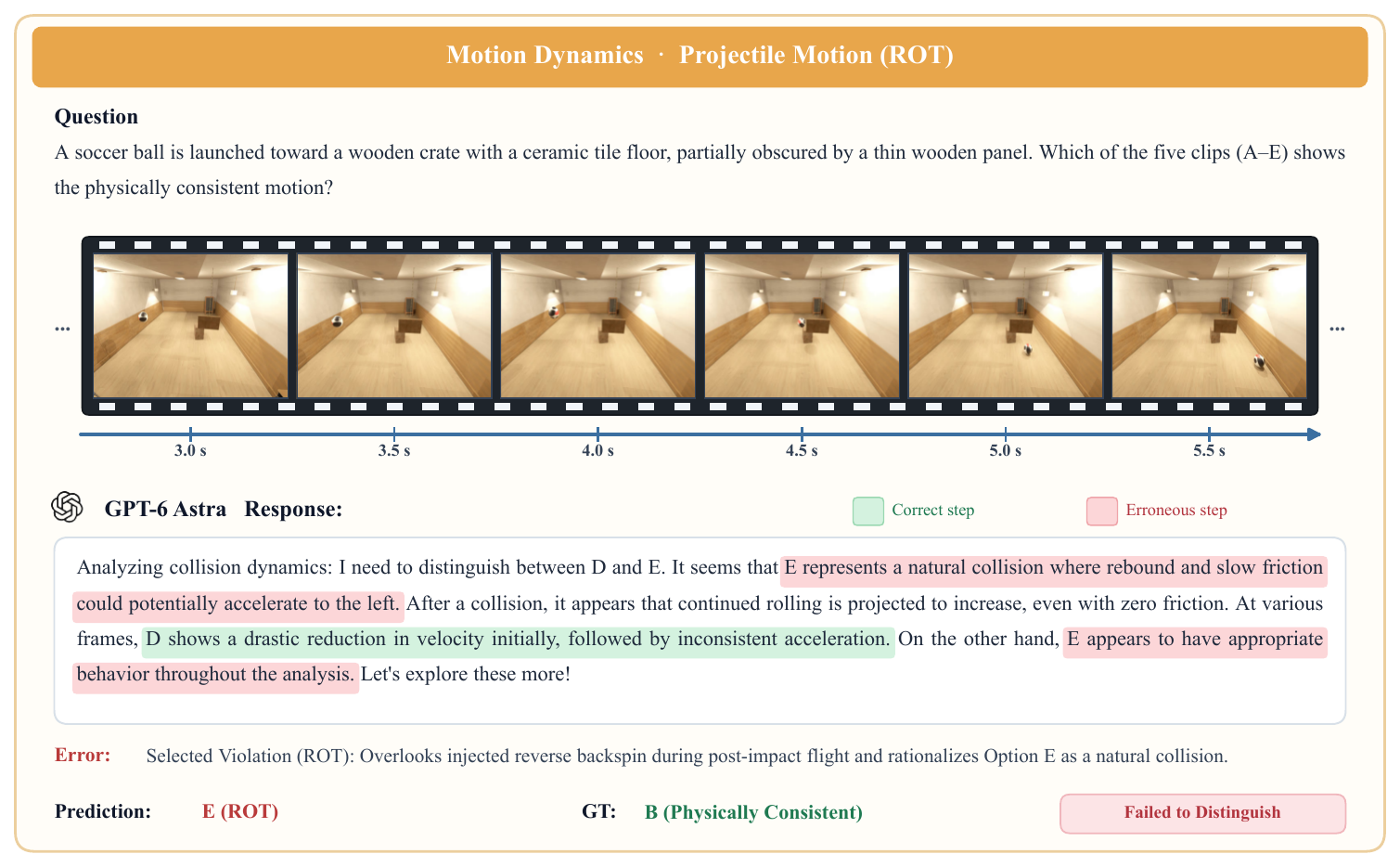}
    \caption{\textbf{Failure case study: GPT-6 Astra on Projectile Motion (ROT).} \textbf{Outcome: Failed to distinguish.} GPT-6 Astra correctly flags Option~D's abrupt velocity drop and inconsistent acceleration (green), but fails to detect the injected reverse backspin in Option~E, rationalizing its post-impact trajectory as a natural frictional rebound (red) and selecting Option~E over GT~Option~B.}
    \label{fig:case_01}
\end{minipage}
\end{center}
\clearpage

\begin{center}
\begin{minipage}{\linewidth}
\captionsetup{type=figure}
    \centering
    \includegraphics[width=\textwidth]{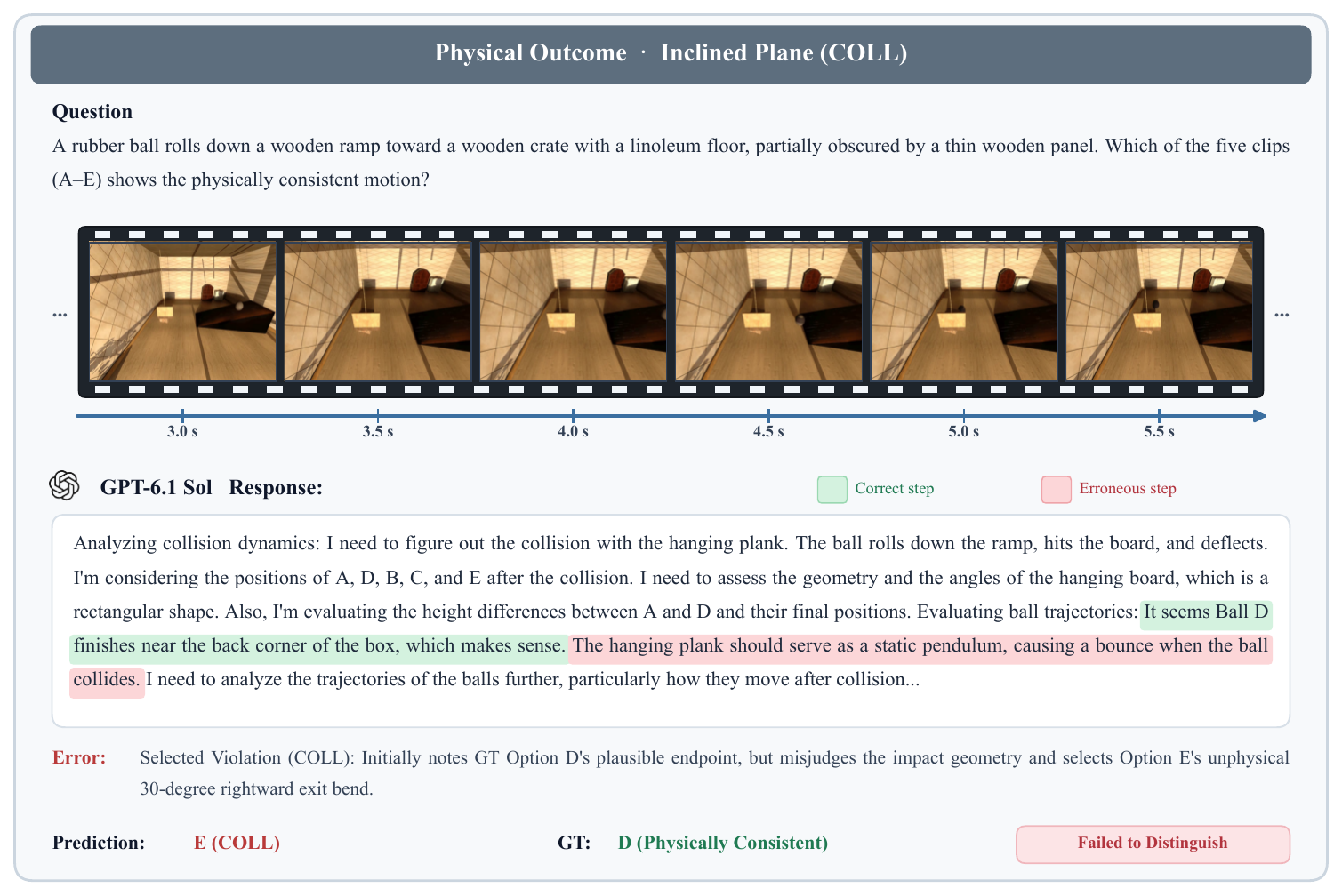}
    \caption{\textbf{Failure case study: GPT-6.1 Sol on Inclined Plane (COLL).} \textbf{Outcome: Failed to distinguish.} GPT-6.1 Sol initially observes that GT~Option~D finishes near the back corner in a physically sensible location (green), yet misinterprets the hanging panel as a stationary obstacle that induces a lateral bounce (red), ultimately selecting Option~E's unphysical $30^\circ$ rightward exit bend over GT~Option~D.}
    \label{fig:case_02}
\end{minipage}
\end{center}
\clearpage

\begin{center}
\begin{minipage}{\linewidth}
\captionsetup{type=figure}
    \centering
    \includegraphics[width=\textwidth]{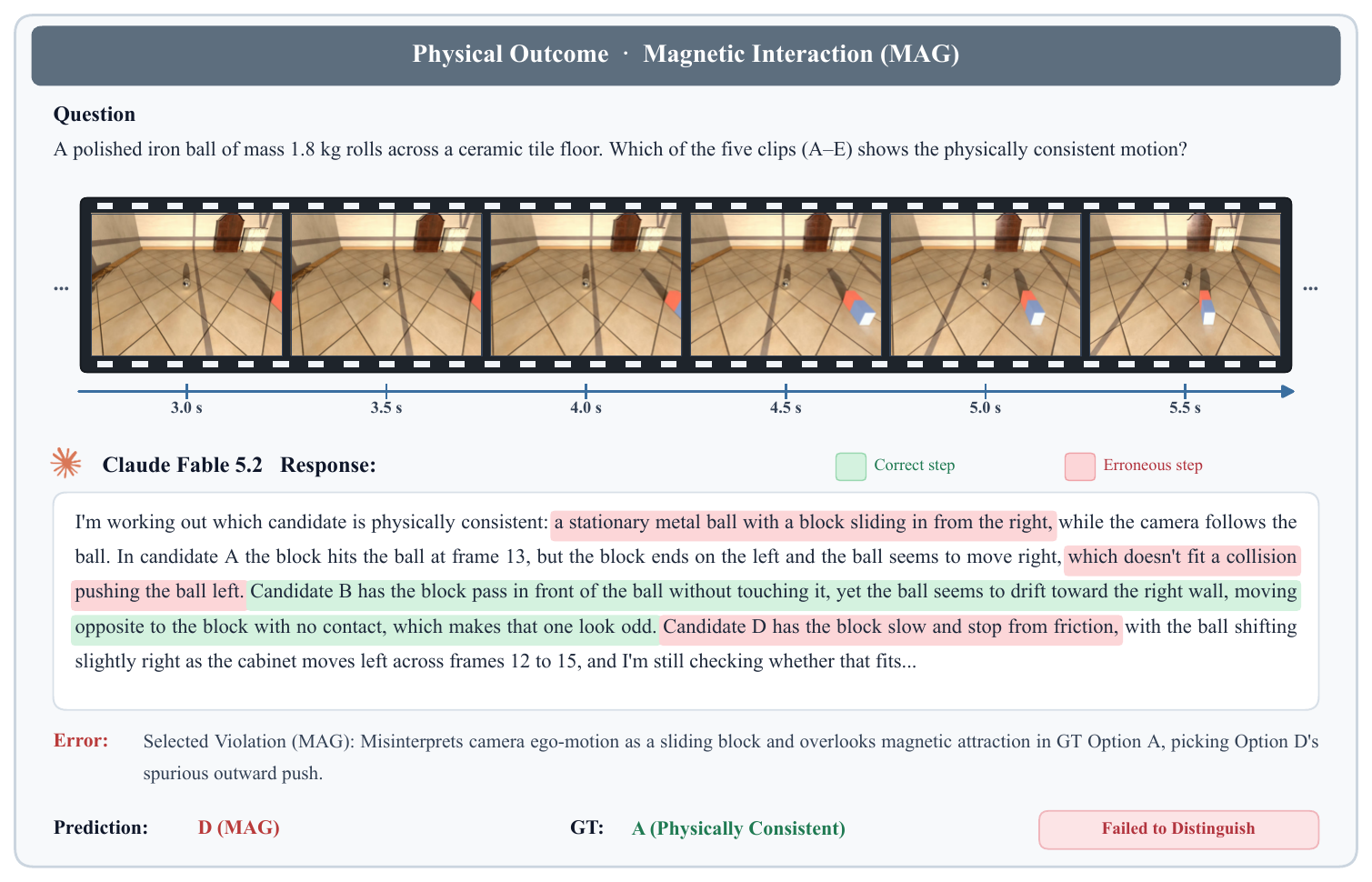}
    \caption{\textbf{Failure case study: Claude Fable 5.2 on Magnetic Interaction (MAG).} \textbf{Outcome: Failed to distinguish.} Although Claude Fable 5.2 correctly eliminates Option~B for contactless drift toward the wall (green), it confuses camera ego-motion for a sliding block approaching a stationary ball and misreads the magnetic attraction in GT~Option~A as an implausible collision (red), selecting Option~D's spurious outward push instead.}
    \label{fig:case_03}
\end{minipage}
\end{center}
\clearpage

\begin{center}
\begin{minipage}{\linewidth}
\captionsetup{type=figure}
    \centering
    \includegraphics[width=\textwidth]{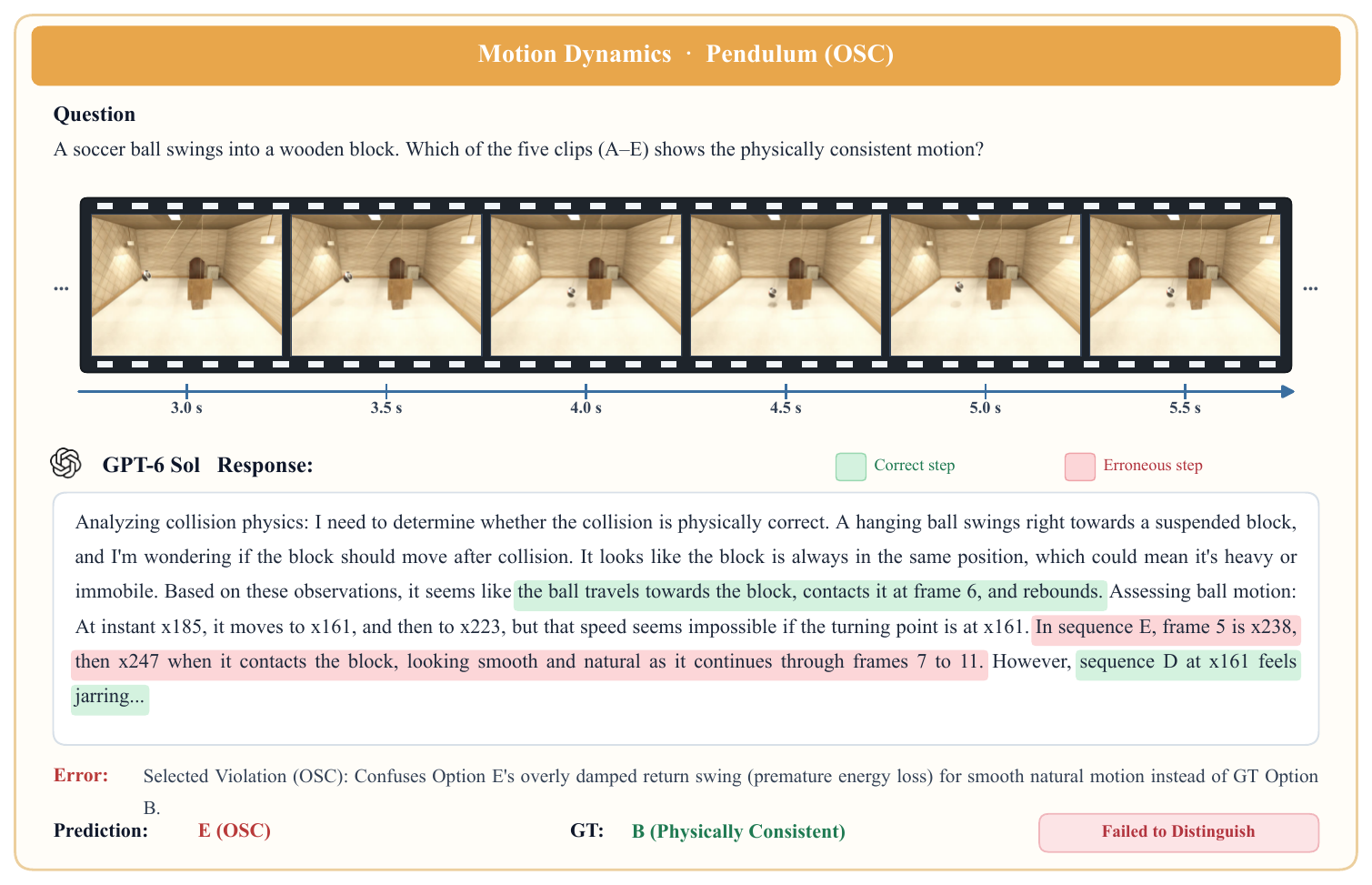}
    \caption{\textbf{Failure case study: GPT-6 Sol on Pendulum (OSC).} \textbf{Outcome: Failed to distinguish.} GPT-6 Sol accurately identifies the frame-6 impact and rejects Option~D's jarring discontinuity (green), but selects Option~E over GT~Option~B (red). It describes the return swing in Option~E as smooth and natural, although the pendulum loses mechanical energy too quickly.}
    \label{fig:case_04}
\end{minipage}
\end{center}
\clearpage

\begin{center}
\begin{minipage}{\linewidth}
\captionsetup{type=figure}
    \centering
    \includegraphics[width=\textwidth]{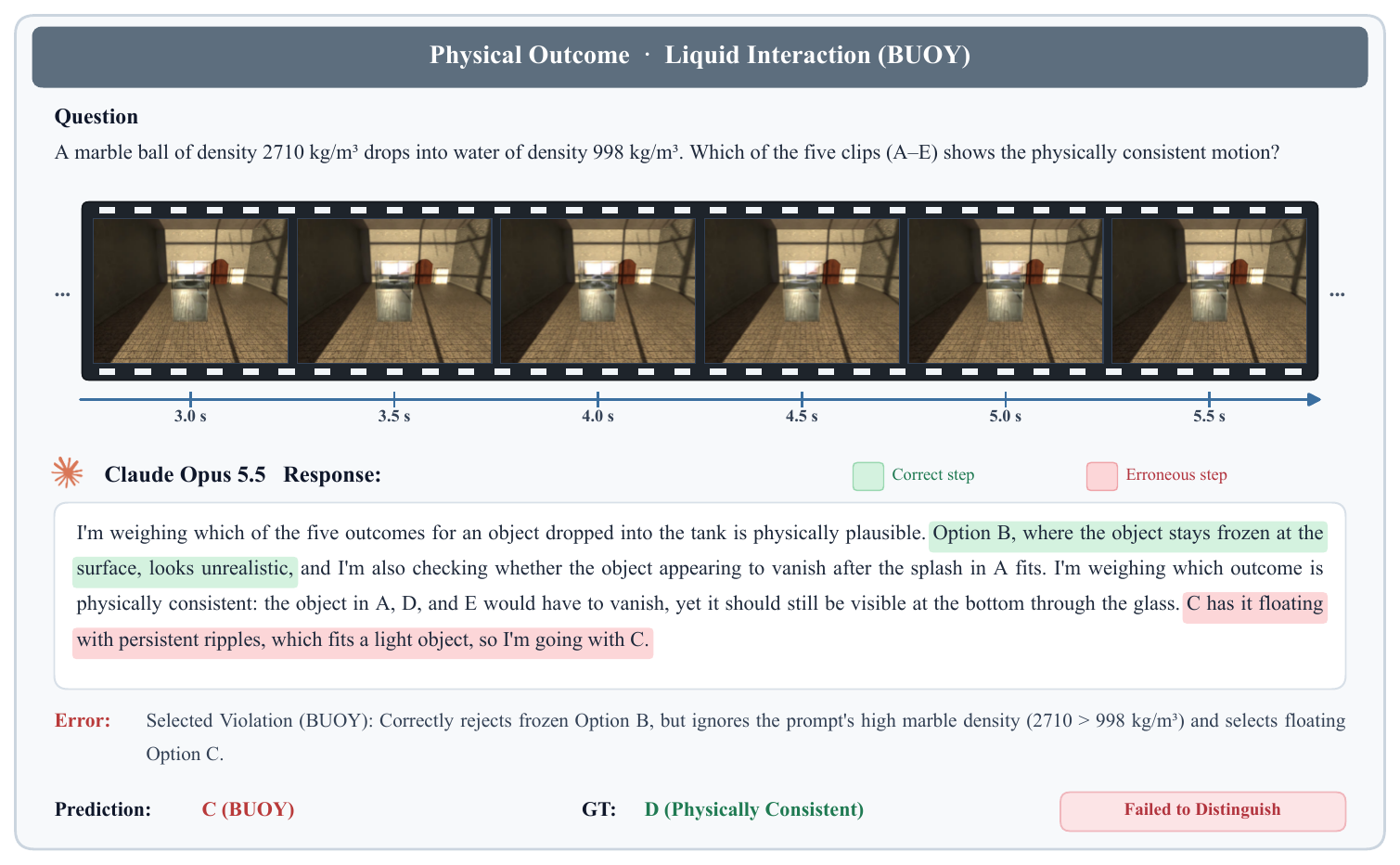}
    \caption{\textbf{Failure case study: Claude Opus 5.5 on Liquid Interaction (BUOY).} \textbf{Outcome: Failed to distinguish.} Claude Opus 5.5 properly rules out Option~B where the sphere freezes on the surface (green), but ignores the explicit density cue in the prompt ($\rho_{\text{marble}}=2710 > \rho_{\text{water}}=998\,\text{kg/m}^3$) and favors Option~C because its floating ripples resemble a light object (red), missing GT~Option~D.}
    \label{fig:case_05}
\end{minipage}
\end{center}
\clearpage

\begin{center}
\begin{minipage}{\linewidth}
\captionsetup{type=figure}
    \centering
    \includegraphics[width=\textwidth]{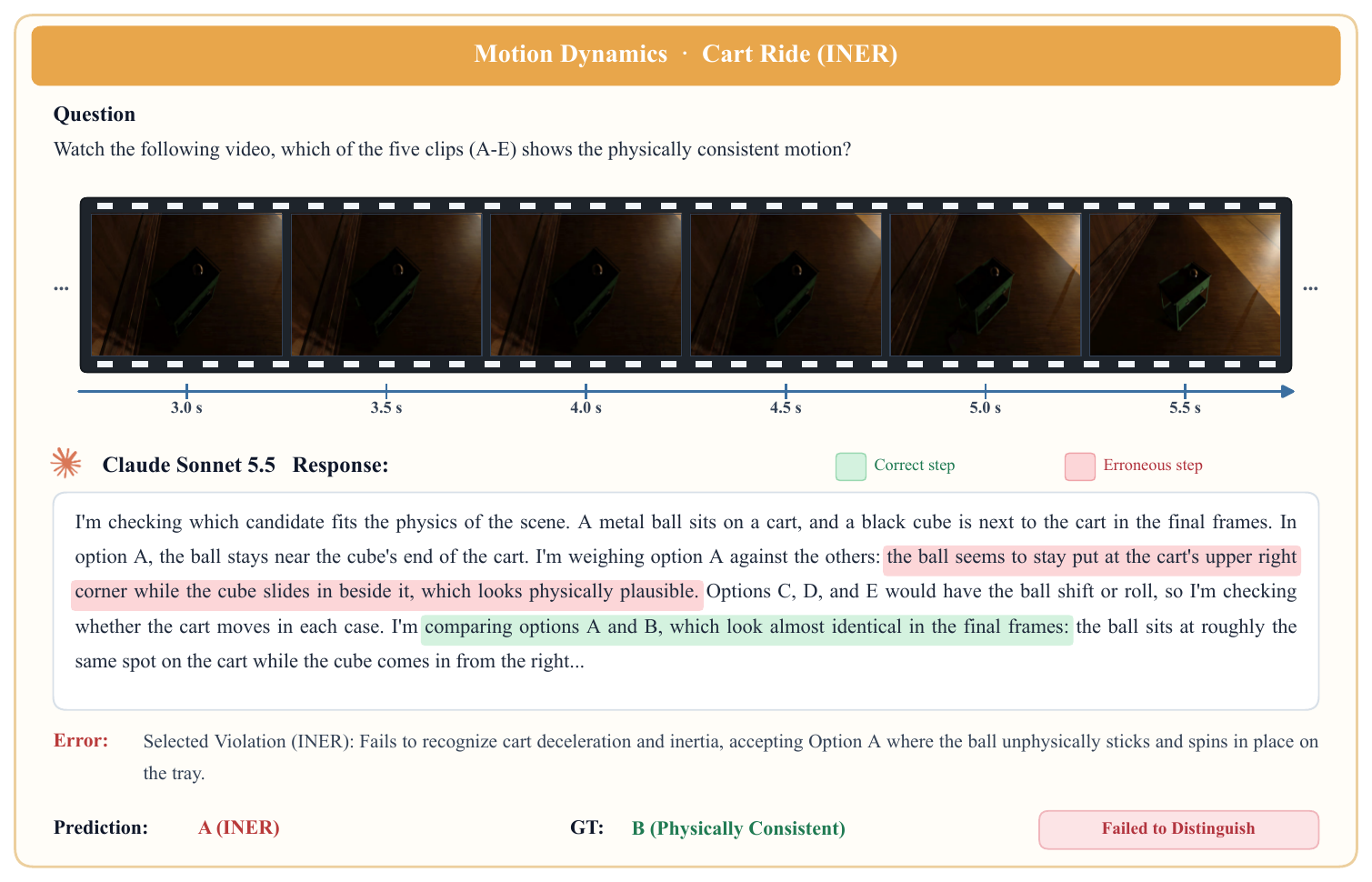}
    \caption{\textbf{Failure case study: Claude Sonnet 5.5 on Cart Ride (INER).} \textbf{Outcome: Failed to distinguish.} Claude Sonnet 5.5 narrows the choice to the visually similar Options~A and~B (green) but overlooks the cart's deceleration and the ball's inertia. It selects Option~A over GT~Option~B (red), even though the ball sticks to the corner and spins in place.}
    \label{fig:case_06}
\end{minipage}
\end{center}
\clearpage

\begin{center}
\begin{minipage}{\linewidth}
\captionsetup{type=figure}
    \centering
    \includegraphics[width=\textwidth]{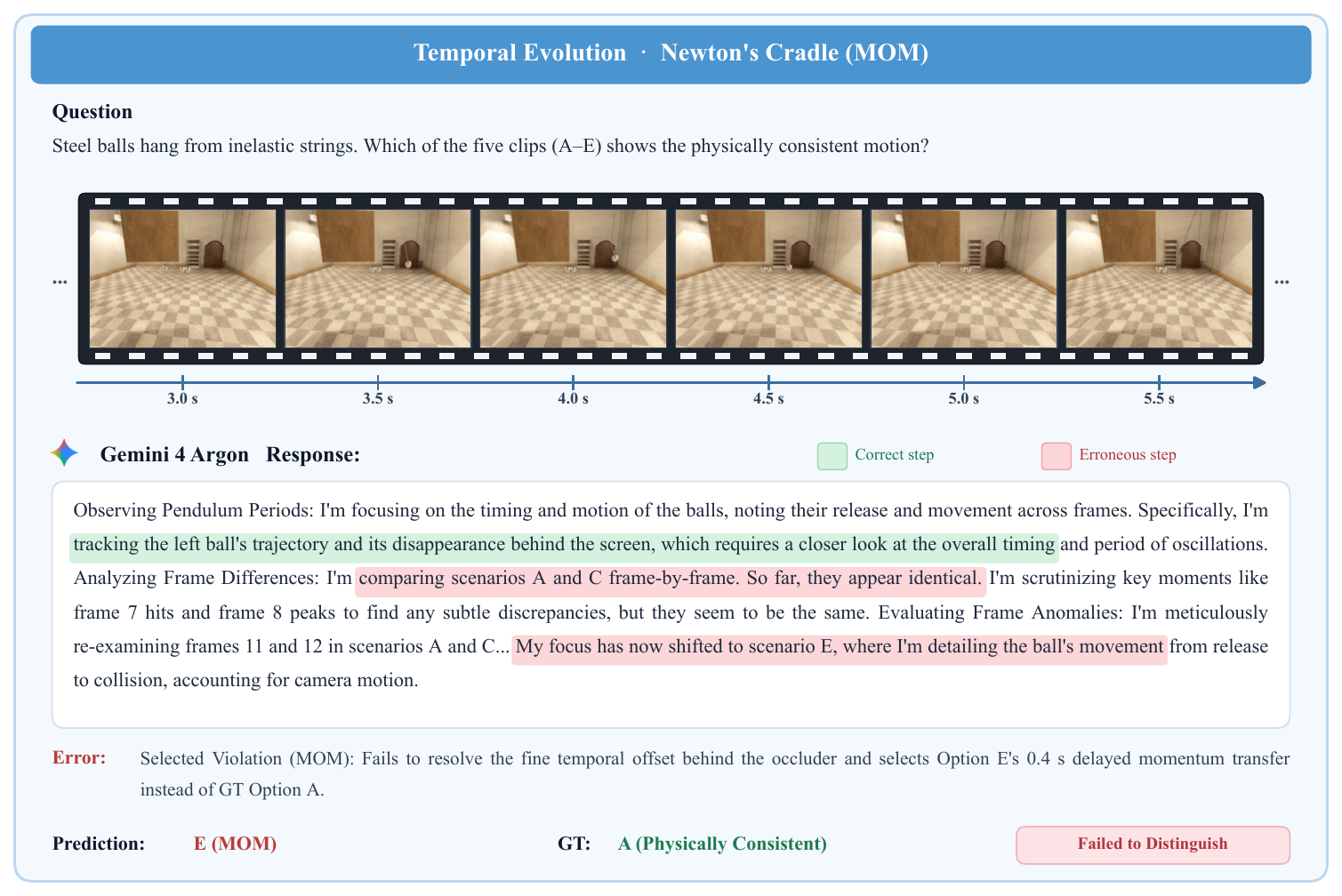}
    \caption{\textbf{Failure case study: Gemini 4 Argon on Newton's Cradle (MOM).} \textbf{Outcome: Failed to distinguish.} Gemini 4 Argon correctly focuses on oscillation timing across the foreground occluder (green), but cannot resolve the sub-second phase difference between candidates, declaring Options~A and~C identical before drifting to Option~E (red), which contains a $0.4\,\text{s}$ delayed momentum transfer rather than GT~Option~A.}
    \label{fig:case_07}
\end{minipage}
\end{center}
\clearpage

\begin{center}
\begin{minipage}{\linewidth}
\captionsetup{type=figure}
    \centering
    \includegraphics[width=\textwidth]{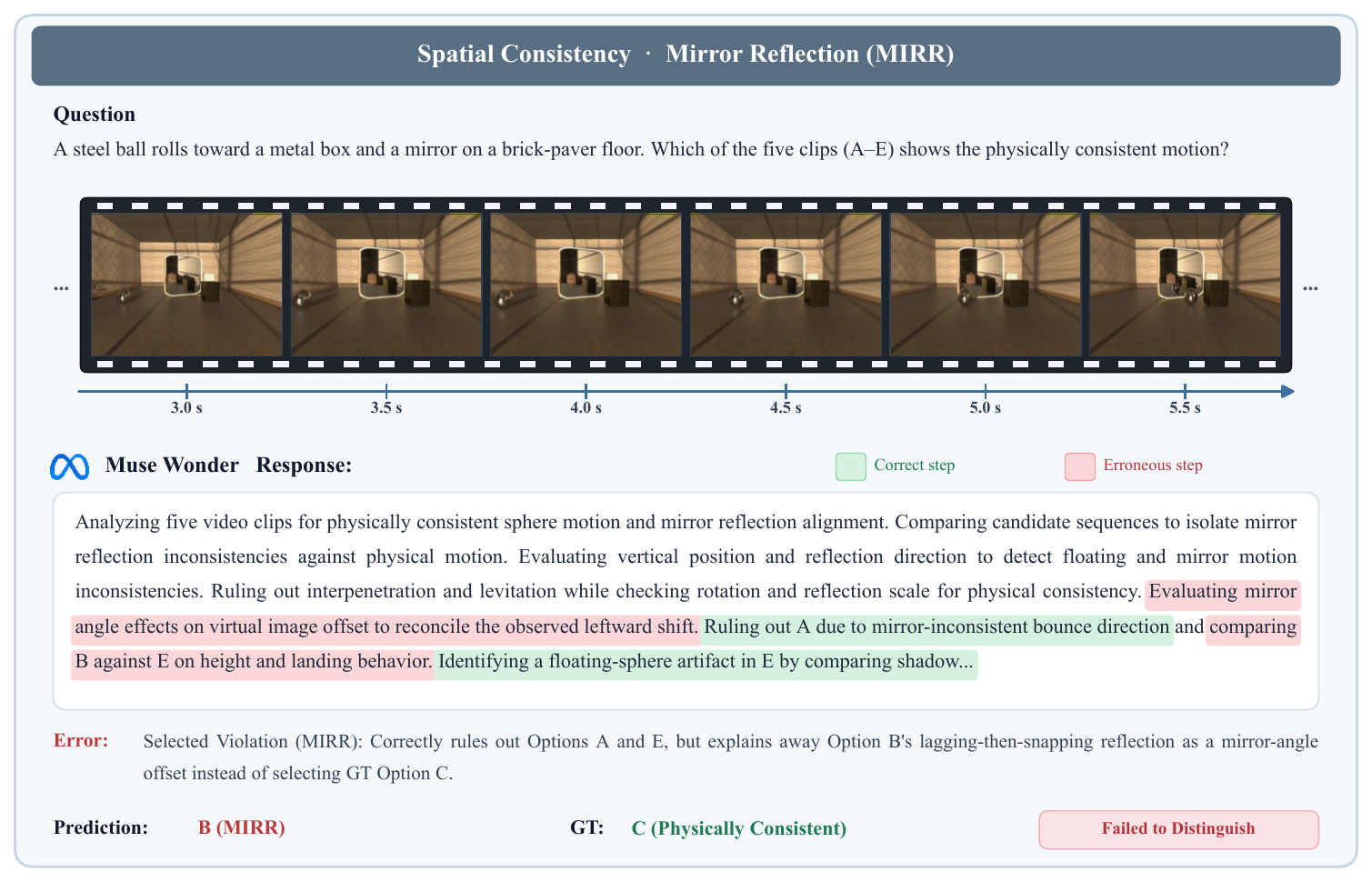}
    \caption{\textbf{Failure case study: Muse Wonder on Mirror Reflection (MIRR).} \textbf{Outcome: Failed to distinguish.} Muse Wonder successfully rules out Option~A for mirror-inconsistent bounce direction and Option~E for a floating-sphere shadow artifact (green), yet rationalizes Option~B's lagging-then-snapping virtual image as a perspective offset (red), selecting Option~B instead of GT~Option~C.}
    \label{fig:case_08}
\end{minipage}
\end{center}
\clearpage

\begin{center}
\begin{minipage}{\linewidth}
\captionsetup{type=figure}
    \centering
    \includegraphics[width=\textwidth]{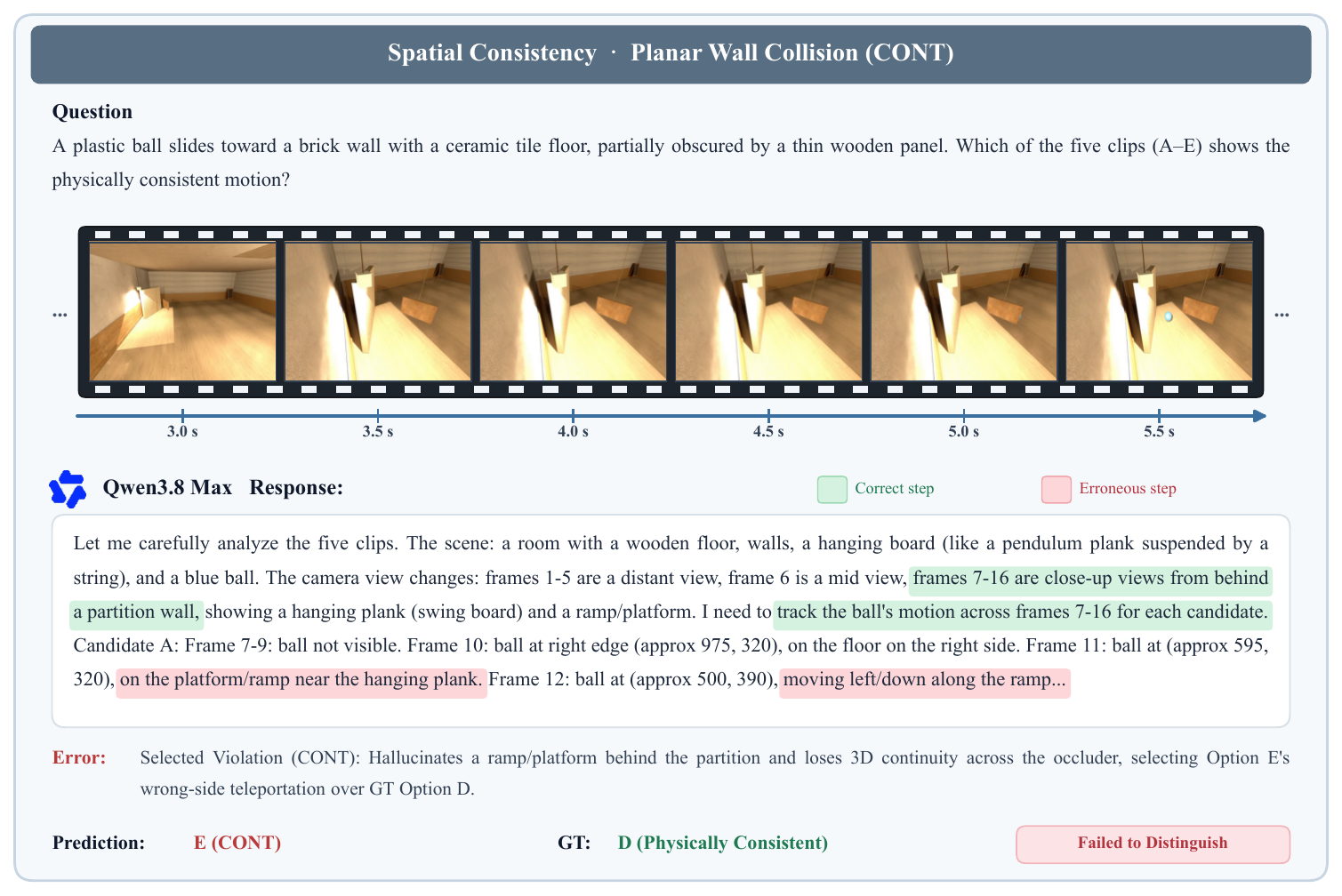}
    \caption{\textbf{Failure case study: Qwen3.8 Max on Planar Wall Collision (CONT).} \textbf{Outcome: Failed to distinguish.} Qwen3.8 Max correctly identifies the camera cut behind the partition wall (green), but hallucinates a non-existent ramp/platform near the hanging plank and loses 3D object continuity across the occluder (red), selecting Option~E's wrong-side teleportation over GT~Option~D.}
    \label{fig:case_09}
\end{minipage}
\end{center}
\clearpage

\begin{center}
\begin{minipage}{\linewidth}
\captionsetup{type=figure}
    \centering
    \includegraphics[width=\textwidth]{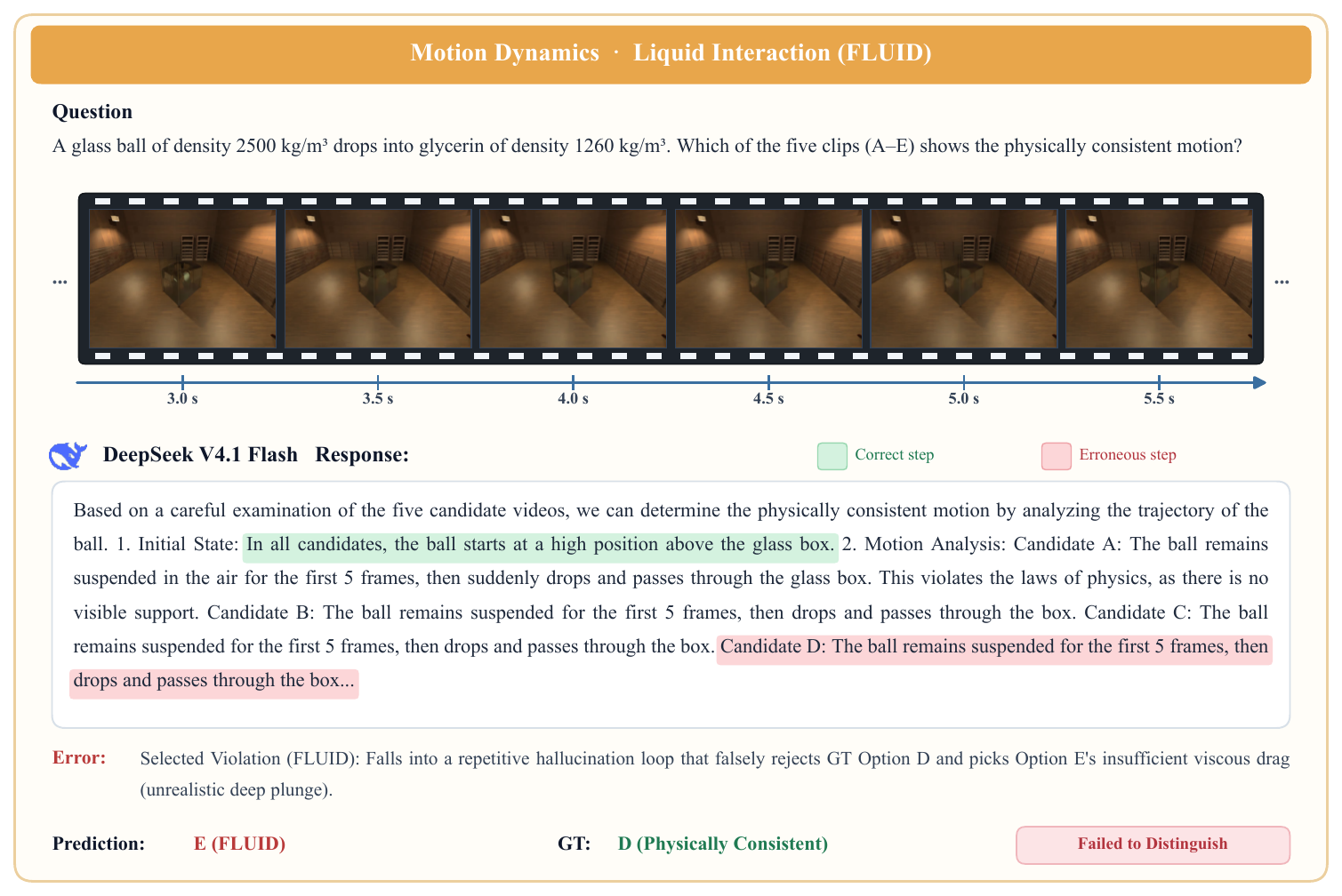}
    \caption{\textbf{Failure case study: DeepSeek V4.1 Flash on Liquid Interaction (FLUID).} \textbf{Outcome: Failed to distinguish.} After accurately noting the ball's initial drop position above the tank (green), DeepSeek V4.1 Flash collapses into a repetitive template that falsely claims Options~A--D all pass through the glass box (red), eliminating GT~Option~D and defaulting to Option~E's under-damped plunge.}
    \label{fig:case_10}
\end{minipage}
\end{center}
\clearpage

\begin{center}
\begin{minipage}{\linewidth}
\captionsetup{type=figure}
    \centering
    \includegraphics[width=\textwidth]{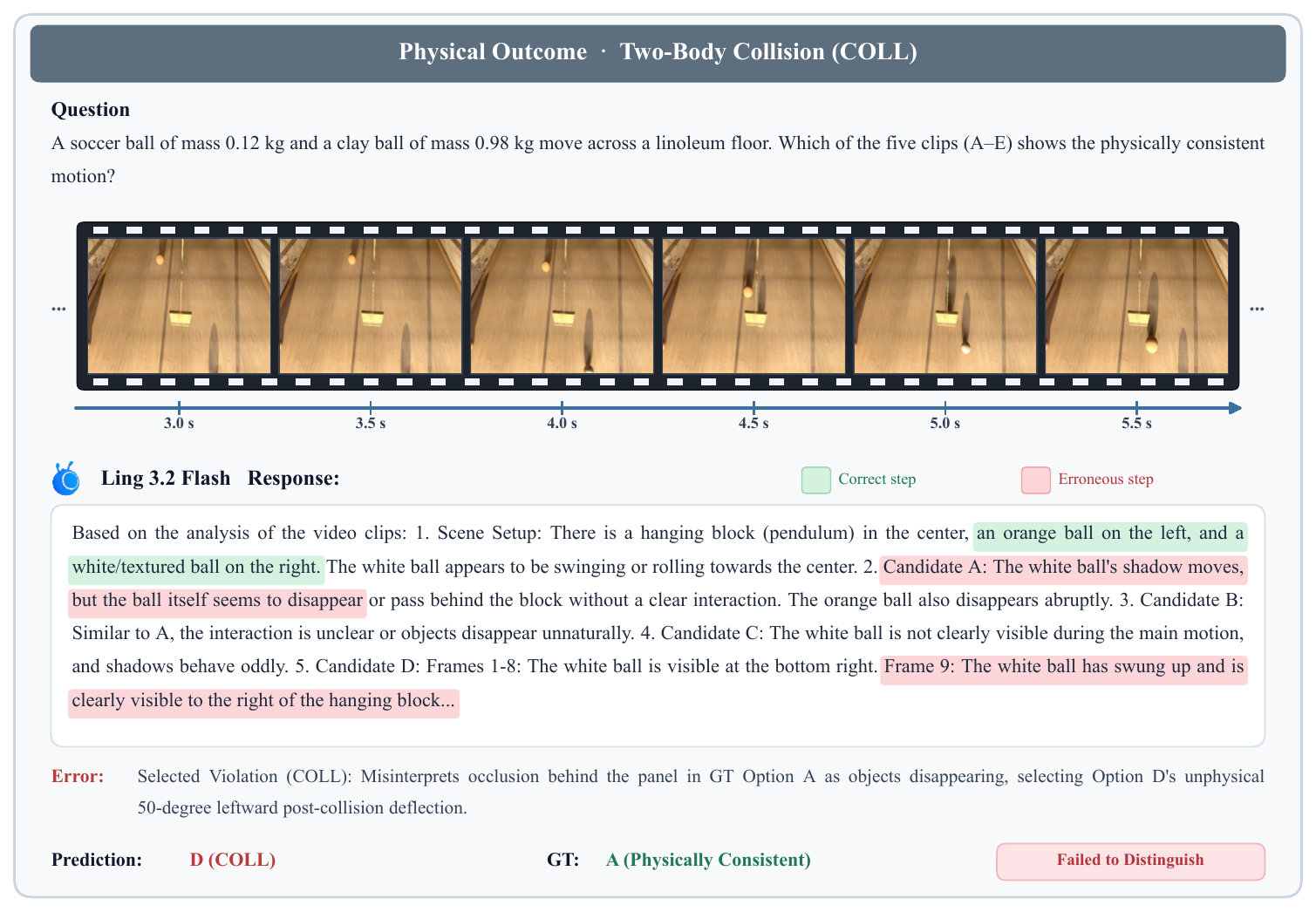}
    \caption{\textbf{Failure case study: Ling 3.2 Flash on Two-Body Collision (COLL).} \textbf{Outcome: Failed to distinguish.} Ling 3.2 Flash identifies the two balls in the initial layout (green), but misinterprets normal foreground occlusion in GT~Option~A as objects abruptly disappearing and misreads Option~D's unphysical $50^\circ$ leftward deflection as a clear swing-up trajectory (red).}
    \label{fig:case_11}
\end{minipage}
\end{center}
\clearpage

\subsection{Correct Reasoning Case Studies}
\label{app:correct_cases}

\par\addvspace{4pt}
\begin{center}
\begin{minipage}{\linewidth}
\captionsetup{type=figure}
    \centering
    \includegraphics[width=\textwidth]{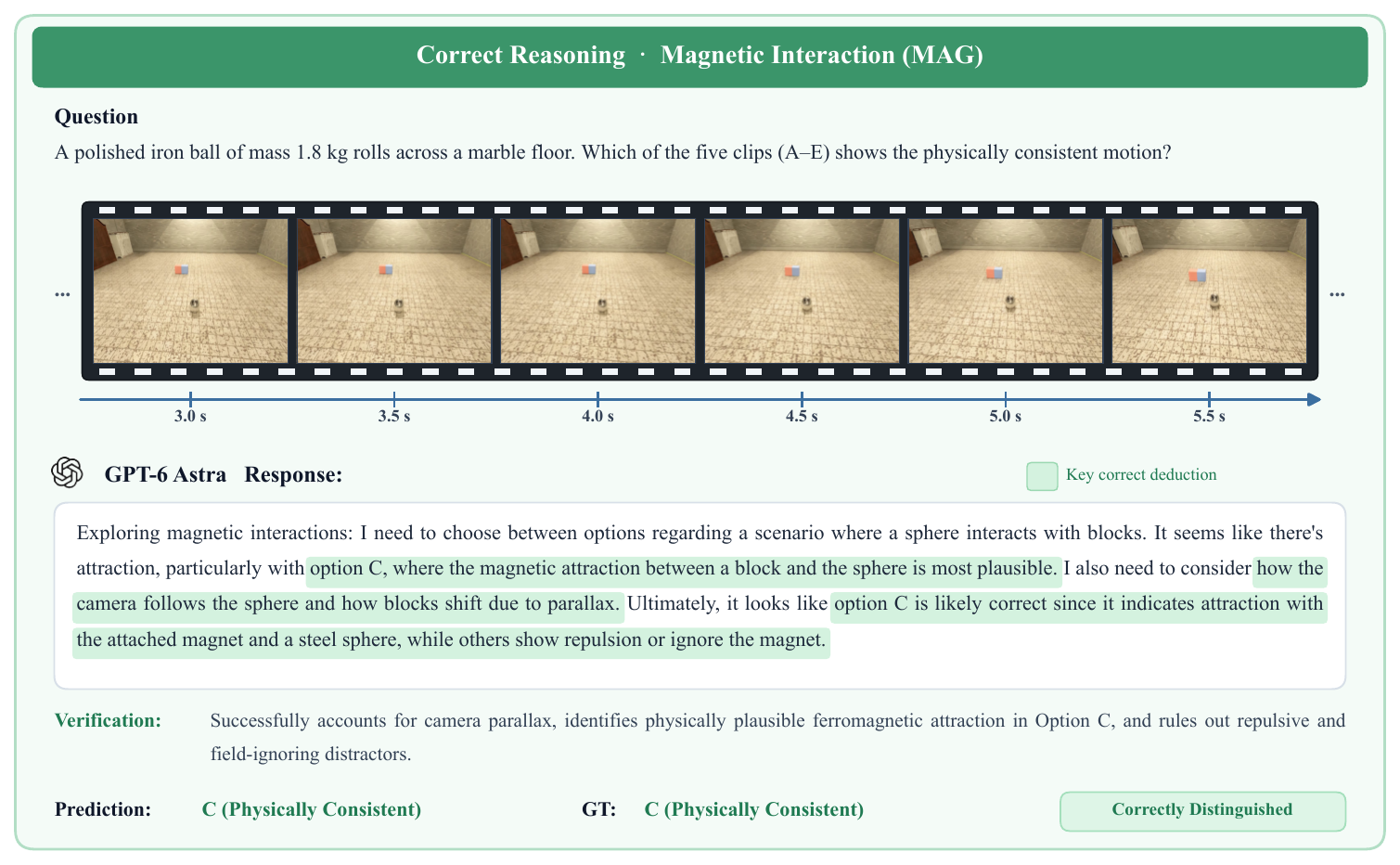}
    \caption{\textbf{Correct case study: GPT-6 Astra on Magnetic Interaction (MAG).} \textbf{Outcome: Correctly distinguished.} Unlike the ego-motion confusion in Fig.~\ref{fig:case_03}, GPT-6 Astra explicitly separates camera parallax from object motion (green), identifies physically consistent ferromagnetic attraction between the steel sphere and the magnet in Option~C, and rejects repulsive and field-ignoring distractors to select GT~Option~C.}
    \label{fig:case_12}
\end{minipage}
\end{center}
\clearpage

\begin{center}
\begin{minipage}{\linewidth}
\captionsetup{type=figure}
    \centering
    \includegraphics[width=\textwidth]{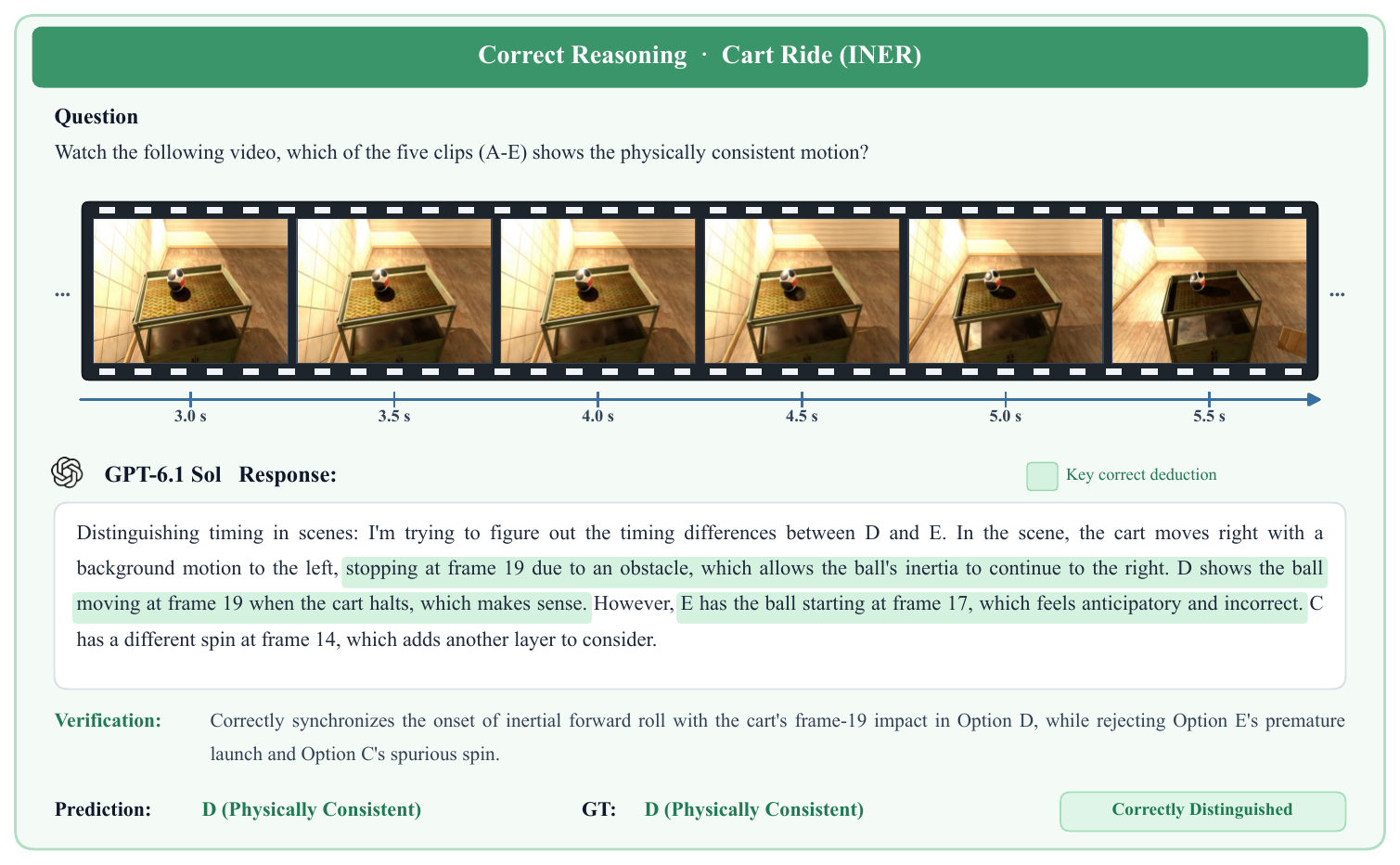}
    \caption{\textbf{Correct case study: GPT-6.1 Sol on Cart Ride (INER).} \textbf{Outcome: Correctly distinguished.} GPT-6.1 Sol precisely aligns the cart's frame-19 obstacle stop with the onset of the ball's inertial forward roll in Option~D (green), while explicitly rejecting Option~E's anticipatory launch at frame~17 and Option~C's spurious spin, successfully isolating GT~Option~D.}
    \label{fig:case_13}
\end{minipage}
\end{center}
\clearpage

\begin{center}
\begin{minipage}{\linewidth}
\captionsetup{type=figure}
    \centering
    \includegraphics[width=\textwidth]{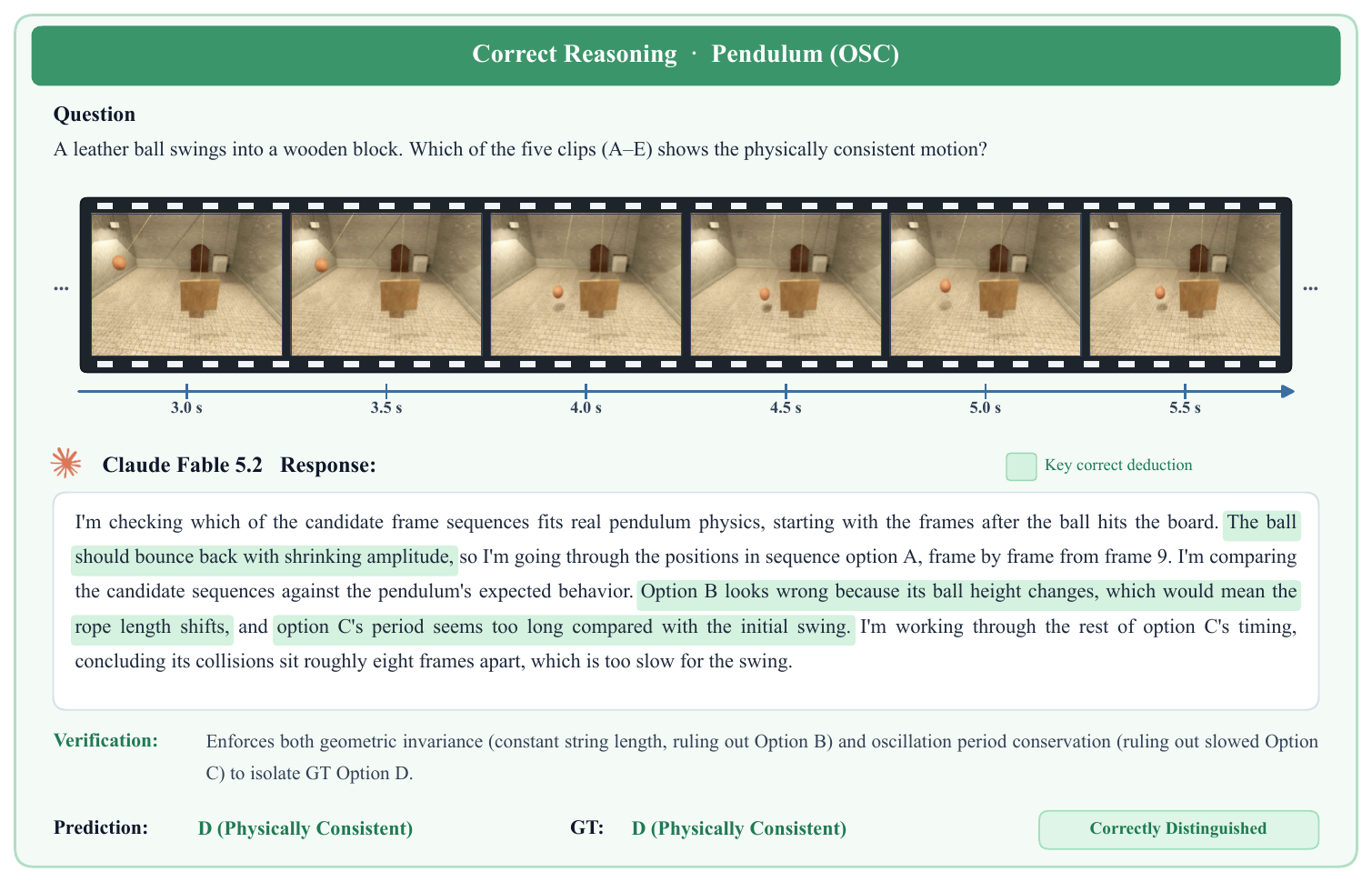}
    \caption{\textbf{Correct case study: Claude Fable 5.2 on Pendulum (OSC).} \textbf{Outcome: Correctly distinguished.} Claude Fable 5.2 uses the fixed string length and the period of the damped oscillation to identify GT~Option~D (green). It rejects Option~B because the pendulum radius changes and Option~C because the eight-frame swing is too slow.}
    \label{fig:case_14}
\end{minipage}
\end{center}
\clearpage

\begin{center}
\begin{minipage}{\linewidth}
\captionsetup{type=figure}
    \centering
    \includegraphics[width=\textwidth]{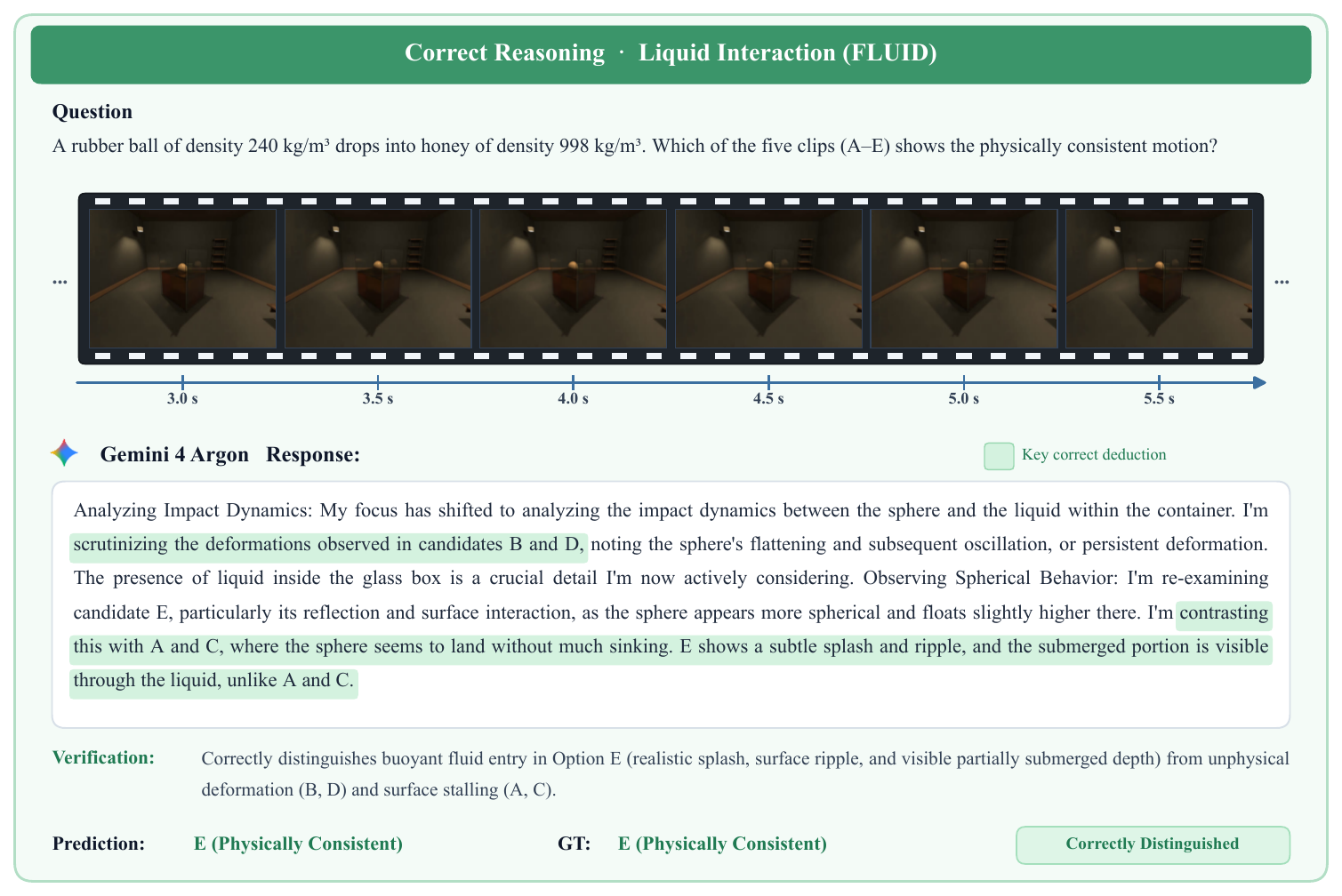}
    \caption{\textbf{Correct case study: Gemini 4 Argon on Liquid Interaction (FLUID).} \textbf{Outcome: Correctly distinguished.} Gemini 4 Argon systematically eliminates unphysical sphere deformations in Options~B and~D and unrealistic surface stalling in Options~A and~C, recognizing Option~E's coherent splash, surface ripple, and visible submerged depth (green) to correctly identify GT~Option~E.}
    \label{fig:case_15}
\end{minipage}
\end{center}

\endgroup

\clearpage
\begingroup
\section{Reproducibility, Data Release, and Ethics}
\label{app:reproducibility_ethics}
\raggedbottom
\clubpenalty=10000
\widowpenalty=10000

\noindent\textbf{Data and code release.}
Following publication, we will publicly release the complete CounterPhys benchmark ($1{,}000$ instances, $5{,}000$ rendered video clips), structured scene metadata, random seeds, minimal context prompts $c_i$, distractor-to-mechanism annotations, and the unified evaluation harness to support independent reproduction and further research.

\vspace{6pt}
\noindent\textbf{Ethics and human study.}
All CounterPhys videos are procedurally generated through physics simulation in synthetic indoor environments and contain no real human subjects, personally identifiable information, or copyrighted media. Human baseline participants were adult volunteers who provided informed consent prior to participation. All collected responses and written rationales are stored under anonymous participant identifiers, without directly identifying personal information.

\endgroup

\clearpage
\endgroup

\stopcontents[appendix]

\end{document}